\pdfoutput=1
\documentclass{article}
\usepackage{microtype}
\usepackage{singlecolumn}
\usepackage{booktabs}
\usepackage{array}

\newcommand{\eightpt}{\fontsize{7.2}{8.8}\selectfont}
\newenvironment{questions}{%
  \begin{list}{(\arabic{enumi})}{\usecounter{enumi}%
    \setlength{\leftmargin}{2em}\setlength{\labelwidth}{1.5em}%
    \setlength{\labelsep}{.5em}\setlength{\itemsep}{1pt}%
    \setlength{\parsep}{0pt}\setlength{\topsep}{2pt}\setlength{\partopsep}{0pt}}%
}{\end{list}}
\title{Non-Identifiability of Volatility and Stochasticity:\\
  Implications for Exploration and Its Interpretation}
\author[ ]{Yueyang Liu}
\affil[ ]{Jones Graduate School of Business, Rice University}
\affil[ ]{yueyl@rice.edu}

\begin{document}

\maketitle

\begin{abstract}
In the classical stationary bandit model, where each arm's latent mean
is fixed over time, the joint distribution of rewards uniquely determines
their decomposition into latent means and zero-mean noise. In Gaussian
and Bernoulli restless bandits, the same reward process can admit a
continuum of decompositions that divide reward variability between
\emph{volatility}, changes in the latent mean, and
\emph{stochasticity}, the noise around it. We show that the choice of decomposition can affect how
much and how often the latent mean changes, as well as the variance and
shape of its posterior, while leaving its posterior mean unchanged. In
two-armed Gaussian bandits with independent noise, changing the
decomposition of the same reward process can make Thompson sampling
explore more and an upper confidence bound (UCB) algorithm explore less. In
Bernoulli bandits, even when each
arm's noise variance is held fixed, the choice of decomposition can change
the behavior of Thompson sampling alone, UCB alone, both,
or neither. Conversely, different exploration rules under different
decompositions can induce the same joint distribution of actions and
observed rewards, limiting what researchers can infer about human
exploration.
\end{abstract}

\section{Introduction}\label{sec:intro}

Suppose two Bayesian agents make identical predictions
about future rewards in a bandit. That is, they agree on
the joint
distribution of rewards across all arms and time steps.
If both use the same algorithm, say Thompson sampling
\citep{thompson1933,russo2018tutorial}, must they select
arms with the same probabilities? In a restless bandit
\citep{whittle1988restless}, the answer can be no.

This is because the same reward process can admit
multiple decompositions into latent means plus zero-mean
noise, and Thompson sampling depends on the posterior
distribution of the latent means. Each decomposition divides
reward variability between \emph{volatility}, changes in
the latent means, and \emph{stochasticity}, the noise around them.
For Gaussian processes, such
non-identifiability is known in time series analysis: the
same process can be written as a signal plus white noise
in multiple ways \citep{tiao1978decomposition,hillmer1982arima}. Rewards in a restless bandit, however, need
not be Gaussian and can even be discrete. Moreover, a
restless bandit is usually modeled by first generating
latent means for each arm and then generating rewards by
adding noise to these latent means, which fixes one
decomposition.

\begin{figure*}[!t]
  \noindent\begin{minipage}[t]{.53\textwidth}
    \vspace{0pt}\centering
    \includegraphics[width=\linewidth]{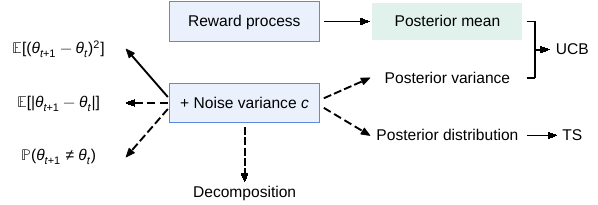}\par
    \vspace{2pt}
    \caption{Solid arrows indicate unique determination in both Gaussian
    and Bernoulli bandits. Dashed arrows indicate unique determination in
    Gaussian bandits, but not necessarily in Bernoulli bandits. The noise
    variance $c$ is constant over time, and Gaussian bandits have
    independent noise.}\label{fig:decomposition}
  \end{minipage}\hfill
  \begin{minipage}[t]{.445\textwidth}
    \vspace{0pt}\setlength{\parskip}{0pt}
    \captionof{table}{Exploration under three decompositions of
    the same Bernoulli reward process for arm~1.}\label{tab:three-bernoulli-decompositions}
    \eightpt
    \setlength{\tabcolsep}{1pt}\renewcommand{\arraystretch}{1.13}
    \begin{tabular*}{\linewidth}{@{\extracolsep{\fill}}lcccc@{}}
      \toprule
        & \multicolumn{2}{c}{$\Delta_t=\theta_{t+1}-\theta_t$}
        & \multicolumn{2}{c@{}}{$\mathbb P(\text{select arm 1})$}\\
      \cmidrule(lr){2-3}\cmidrule(lr){4-5}
      Decomposition & $\mathbb E[|\Delta_t|]$ & $\mathbb P(\Delta_t\ne 0)$ & TS & TS $+$ bonus \\
      \midrule
      Volatility clustering & $0.265$ & $0.475$ & $\mathbf{0.542}$ & $0.600$ \\
      Long memory           & $0.292$ & $0.640$ & $\mathbf{0.542}$ & $0.600$ \\
      Spread E              & $0.294$ & $0.609$ & $0.488$ & $\mathbf{0.542}$ \\
      \bottomrule
    \end{tabular*}\par
    \vspace{2pt}
    \emph{Note.} Arm 2 has known success probability $0.7$. Across
    all three decompositions, arm 1 has $c=0.12$ and, after a
    success on its first pull, posterior mean $0.590$ and variance
    $0.1219$. TS $+$ bonus adds half the posterior standard deviation of
    each arm's latent mean to its Thompson sample. See
    Appendix~\ref{app:table1} for the derivation.
  \end{minipage}
\end{figure*}

Because a decomposition is typically fixed when a model is
specified, its effect on exploration can easily go unnoticed,
in Gaussian bandits and beyond. We therefore examine how the
choice of decomposition affects exploration while holding both
the reward process and the exploration rule fixed. We
show that different decompositions of the same bandit can
lead Thompson sampling to select arms with different
probabilities. In Gaussian bandits, the more of the reward's variance
an agent attributes to noise, the less uncertainty remains about
the latent mean, so Thompson sampling can behave differently.
What is more, in Bernoulli bandits, the decomposition can also matter
through the richer structure of the latent means beyond what
the noise variance alone captures.

Studies of human exploration face the converse problem:
inferring which exploration rule a learner uses from
their actions and observed rewards \citep{wilson2014humans,schulz2019algorithmic}. The rules considered
typically correspond to added decision noise, Thompson
sampling, and upper confidence bound (UCB) algorithms
\citep{srinivas2010gaussian}, as in \citet{gershman2018deconstructing}. Some
studies analyze data from restless bandit experiments under
a fixed decomposition, often the one used to generate the
rewards (\citealp{chakroun2020dopaminergic,wiehler2021attenuated,fan2023trait};
see also \citealp{danwitz2022parameter}, for a simulation study). Other studies, using
stationary or restless bandit tasks, jointly estimate parameters of the
learner's reward model and exploration rule \citep{daw2006cortical,speekenbrink2015uncertainty,guo2021revisiting},
allowing the reward process assumed by the learner to
differ from the actual reward process.

We show that a learner's exploration rule need not be
identifiable, even when their beliefs about the reward
process are correct. Crucially, researchers must
disentangle the effects of two unobserved objects: the
decomposition the learner adopts and the exploration rule
they follow. Different exploration rules paired
with different decompositions of the same reward process
can induce exactly the same joint distribution of actions
and observed rewards.

More broadly, we seek to understand what the reward
process alone determines and what can still vary across
its decompositions. To this end, we ask four
questions.

\begin{questions}
\item What decompositions into a latent mean and zero-mean noise
does a reward process admit?
\item Across these decompositions, what does the reward
process reveal about how much and how often the latent
mean changes, and about its posterior distribution given
a history? What more does the noise variance reveal, and
what is left to the decomposition?
\item How, in turn, does the choice of decomposition
affect how algorithms such as Thompson sampling and UCB
explore?
\item Conversely, can researchers identify a
learner's exploration rule from their actions and
observed rewards?
\end{questions}

We address each of these questions in two widely used
models of restless bandits, first in Gaussian bandits
and then in Bernoulli bandits
\citep{bogunovic2016timevarying,meshram2017hidden,jung2019nonepisodic,liu2023predictive}.
In Gaussian bandits, we assume that the noise is i.i.d.\ over time and
independent of the latent mean process. In Bernoulli bandits, we allow the
noise distribution to depend on the current latent mean, as is generally
necessary for binary rewards. Since a Gaussian process
is fully characterized by its mean and covariance
functions, we can exploit this structure to sharpen our
general results. In Bernoulli bandits, however, despite
the simplicity of binary rewards, the underlying success
probabilities can differ considerably both in how they
are distributed at any given time and in how they evolve
over time. It is therefore worth examining which of the
Gaussian results carry over to Bernoulli bandits and
what phenomena arise that cannot occur in the Gaussian
setting.

\subsection{Contributions}\label{sec:contributions}

\textbf{Decompositions of the reward process.}
We show that a single reward process can admit a continuum of
decompositions in both Gaussian and Bernoulli restless bandits.
In Gaussian bandits, the possible noise variances for a given arm
form an interval, and each variance uniquely determines the
decomposition in distribution. In Bernoulli bandits, the noise
variance can vary over time. Among decompositions whose noise
variance is constant over time, the possible variances again form
an interval, but a given variance need not uniquely determine the
decomposition.

Commonly used decompositions do not hold a special position among all
possible decompositions of the same reward process: they need not have
the largest or the smallest noise variance.
We show this for a Gaussian arm with an AR(1) latent mean,
where ARMA(1,1) decompositions of the same arm can have higher
or lower noise variance. The same holds for a Bernoulli arm
under the \emph{regime-switching} decomposition, in which the latent mean
$\theta_t$ equals the hidden state $s_t$ of a two-state Markov~chain.

To illustrate how much the latent dynamics can vary at a fixed
noise variance, we construct two decompositions of this Bernoulli
arm (Table~\ref{tab:three-bernoulli-decompositions}, first two rows).
In both, the latent mean equals $s_t$ during calm spells.
During volatile spells, we draw it afresh each period from a
distribution with mean $s_t$.
Under \emph{volatility clustering}, spell lengths are geometric and
the latent mean process is a finite-state Markov chain.
Under \emph{\mbox{long~memory}}, spell lengths are heavy-tailed.
We show that no finite-state hidden Markov model can generate
this latent mean process.

\begingroup\clubpenalty=10000 %
\textbf{Variation in the latent mean and posterior uncertainty.}
We study volatility in Bayesian restless bandits in terms of how much and
how often the latent mean $\theta_t$ changes. Our choice of measures is
motivated by frequentist regret bounds that depend on the total variation
\citep{besbes2014nonstationary} or the number of changes
\citep{garivier2011switching} of $\theta_t$. Since Thompson sampling and UCB
use posterior beliefs about $\theta_t$ to guide exploration, we also
study how these beliefs depend on the decomposition.
\par\endgroup

Figure~\ref{fig:decomposition} summarizes our results for a fixed reward
process. In both Gaussian and Bernoulli bandits, the reward process
alone determines the posterior mean of $\theta_t$ after every history
and, together with the noise variance $c$, determines the expected
squared change in $\theta_t$ (solid arrows). Specifically, increasing $c$ by $\delta$
reduces this expected squared change by $2\delta$. In Gaussian bandits, $c$ also determines the remaining quantities
(dashed arrows). For example, the same increase in $c$ reduces the
posterior variance by $\delta$ after every history, a property
that need not hold for Bernoulli rewards.

Moreover, in Bernoulli bandits, differences in how much and how often
the latent mean changes need not be reflected in posterior uncertainty.
For example, the \emph{volatility \mbox{clustering}} and
\emph{\mbox{long~memory}} decompositions differ on both measures of
variation in the latent mean reported in Table~\ref{tab:three-bernoulli-decompositions},
yet yield identical posterior distributions of $\theta_t$ after every
history. To see why, note that conditional on the state $s_t$, the reward
has success probability $s_t$ whether the period is calm or volatile. The
rewards thus reveal nothing about which periods are calm or volatile.
After every history, both decompositions yield the same posterior
distribution of $s_t$, and conditional on $s_t$, the current period
remains volatile with probability one half. Since both decompositions use
the same conditional distribution of $\theta_t$ given $s_t$ and whether
the period is volatile, they yield identical posterior distributions of
$\theta_t$.

\textbf{Exploration by Thompson sampling and UCB.}
As Figure~\ref{fig:decomposition} illustrates, in Gaussian bandits, the noise variances uniquely determine the
posterior distributions of the latent means and hence the behavior of
both Thompson sampling and UCB for a fixed reward process. In
Bernoulli bandits, the noise variances need not determine the behavior
of either algorithm. Since the reward process determines the posterior
means, UCB depends on the decomposition only through the posterior
variances, whereas Thompson sampling can also depend on posterior
shape.

In two-armed Gaussian bandits, we characterize
how changes in either arm's noise variance affect exploration. One
implication is that when the two arms share the same noise variance,
increasing it makes Thompson sampling less likely, and UCB weakly more likely, to select
the arm with the lower posterior mean. Both posterior variances
decrease by the same amount, so their sum decreases and Thompson
sampling acts more greedily. Yet the smaller standard deviation
decreases by more, which widens the gap between the UCB bonuses in
favor of the more uncertain arm. This changes UCB's action only if
that arm has the lower posterior mean.

Prior work has explicitly adjusted the sampling variance of Thompson
sampling to guide exploration \citep[e.g.,][]{chapelle2011empirical,agrawal2013linear}. We show
that in restless bandits, such adjustments can arise implicitly
through the choice of decomposition. Even under exact Thompson
sampling, the sampling variance can differ across decompositions of
the same reward process.

In Bernoulli bandits, we show that even holding the noise variances
fixed, the choice of decomposition can
change the behavior of either algorithm alone,
both, or neither. Table~\ref{tab:three-bernoulli-decompositions}
illustrates two of the four cases. All three decompositions yield
identical posterior means and variances after every history, so UCB
behaves identically. After a success on the first pull of arm~1,
however, Thompson sampling selects it again with probability 0.542
under \emph{volatility clustering} and \emph{\mbox{long~memory}}, but
only 0.488 under \emph{Spread~E}.

\textbf{Identifiability of exploration rules.}
In Gaussian bandits, two sources of random
exploration, Thompson sampling and decision noise, need not be
distinguishable based on actions and observed rewards. Recall that increasing an arm's noise variance by $\delta$
reduces its posterior variance by $\delta$ after every history. Adding
independent $\mathcal N(0,\delta)$ decision noise to each Thompson sample
exactly offsets this reduction. Consequently, increasing every
arm's noise variance by $\delta$ while adding this decision noise to
Thompson sampling leaves the joint distribution of actions and
observed rewards unchanged.

In Bernoulli bandits, even the presence of directed exploration, in
the form of a UCB-style uncertainty bonus added to each Thompson
sample, can be unidentifiable. In
Table~\ref{tab:three-bernoulli-decompositions}, for example, the bonus
raises the probability of selecting arm~1 under \emph{Spread~E} from
0.488 to 0.542, exactly matching that of Thompson sampling alone under
\emph{volatility clustering} or \emph{\mbox{long~memory}}. We show
that this equality in fact holds after every history, even though all
three decompositions agree on each arm's
posterior mean and variance. In Gaussian bandits, by contrast, posterior means and
variances determine the entire posterior distribution, so with these
held fixed, no change of decomposition can offset the effect of the
bonus.

\subsection{Related Work}\label{sec:related}

\textbf{Restless and non-stationary bandits.}
In restless bandits, every arm evolves whether or not it is pulled
\citep{whittle1988restless,slivkins2008adapting,granmo2010kalman,gupta2011dynamic,meshram2017hidden,jung2019episodic,min2023nonstationary,gornet2024restless,trella2025latent}.
Prior work on restless and non-stationary bandits has modeled the mean
reward of each arm as following an AR(1) process
\citep{kuhn2015autoregressive,bogunovic2016timevarying,kuhn2017wireless,chen2023autoregressive,liu2023predictive},
switching between regimes
\citep{kuhn2017wireless,jung2019nonepisodic,zhou2021regime,jiang2023online},
or being redrawn at random times
\citep{mellor2013switching,viappiani2013resets,liu2023predictive}.
Bayesian models of restless bandits typically specify a particular
decomposition of the reward process.
Frequentist regret bounds for non-stationary bandits often depend on the
total variation in mean rewards
\citep{besbes2014nonstationary,cheung2019learning,russac2019weighted,chen2019new}
or the number of times they change
\citep{garivier2011switching,liu2018change,cao2019nearly,auer2019adaptively,chen2019new,besson2022efficient,suk2022tracking,abbasi2023new}.
We study Bayesian counterparts of these quantities and show that they can
differ across decompositions of the same reward process.

\textbf{Identifiability of latent processes.}
\citet{liu2023definition} note that the same i.i.d.\ rewards can arise
from either constant or time-varying latent means. Bringing classical time series results \citep{tiao1978decomposition,hillmer1982arima,bell1984issues} to
Gaussian restless bandits, we show that a single reward process
can admit a continuum of decompositions and that an AR(1)
decomposition need not maximize or minimize noise variance.
Prior work on finite-state hidden Markov models (HMMs) studies
observational equivalence \citep{blackwell1957,gilbert1959,ito1992identifiability} and parameter identifiability \citep{petrie1969,allman2009,gassiat2016inference} within this class.
In Bernoulli restless bandits, we show that the
\emph{regime-switching} decomposition likewise need not attain either endpoint of the noise variance
interval. Even with the joint distribution of rewards and the
noise variance held fixed, the latent mean can be a finite-state
Markov chain under one decomposition and admit no finite-state
HMM representation under another.

\textbf{Volatility and stochasticity.}
A line of work studies how volatility,
changes in the latent mean, and
stochasticity, noise around it, affect
learning and exploration
\citep{yu2005uncertainty,
behrens2007learning,nassar2010approximately,
mathys2011bayesian,payzan2011risk,
piray2021model,piray2024computational,
pulcu2025humans,yan2025distinct,
fang2026inferring,piray2026uncertainty}. In
these works, the two are defined within a
given model of the latent mean and the noise,
so that changing either one changes the
reward process. We instead fix the reward
process and compare its decompositions,
across which lower stochasticity comes with
higher volatility.

\textbf{Sampling variance in Thompson sampling.}
Prior work has adjusted the sampling variance
relative to standard Thompson sampling to
guide exploration and improve performance in
both stationary and restless bandits
\citep{chapelle2011empirical,
gupta2011dynamic,agrawal2013linear,
abeille2017linear,chowdhury2017kernelized,
raj2017taming,jin2021mots,liu2023predictive,
qi2023discounted,fiandri2024sliding,
halder2025stable,qi2025thompson,
zhu2025adaptive,yan2026optimism}. We show that
in restless bandits, the sampling variance
can differ across decompositions of the same
reward process even under exact Thompson
sampling. In the Gaussian case, changing the decomposition leaves the
posterior mean of each arm's latent mean unchanged and shifts its posterior
variance by a constant across all histories.

\textbf{Inferring human exploration strategies.}
A growing literature uses both stationary and
restless bandit tasks to infer how humans
explore \citep{daw2006cortical,
wilson2014humans,speekenbrink2015uncertainty,
gershman2018deconstructing,
chakroun2020dopaminergic}. Among the
strategies studied are directed exploration
and two forms of random exploration, one
driven by decision noise and the other by
uncertainty \citep{thurstone1927,wilson2014humans,
gershman2018deconstructing,gershman2019uncertainty,
schulz2019algorithmic,tomov2020dissociable,
dubois2021human,wilson2021balancing,fan2023trait}. \citet{speekenbrink2019identifiability} shows that, in Gaussian
random walk bandits, two learners who assume different reward processes
can have identical choice probabilities when both use softmax or both use
UCB. We show that the exploration rule itself need not be identifiable,
and this holds even when the two learners agree on the reward process. In
both Gaussian and Bernoulli restless bandits, different exploration rules
under different decompositions can induce the same joint distribution of actions and observed rewards.

\subsection{Outline}

Section~\ref{sec:setting} introduces the model and basic definitions.
Section~\ref{sec:split} examines which decompositions a reward process
admits, and Section~\ref{sec:matter} how the choice among them affects
variation in the latent mean and posterior uncertainty. Building on these
results, Section~\ref{sec:explore} studies how the decomposition affects
exploration by Thompson sampling and UCB, while
Section~\ref{sec:observer} addresses the converse question of identifying
human exploration rules from observed actions and rewards.
Section~\ref{sec:discussion} concludes.

\section{Problem Setting}\label{sec:setting}

We consider restless bandits with a finite set of independent arms
$\mathcal A$. Pulling arm $a\in\mathcal A$ at time
$t\in\mathbb N=\{1,2,\dots\}$ yields the reward $R_{t,a}$,
which has a finite second moment, and the rewards of every arm evolve
whether or not the arm is pulled.
We call the bandit a \emph{Gaussian restless bandit} if each reward
process is Gaussian, and a \emph{Bernoulli restless bandit} if every
reward takes values in $\{0,1\}$.

A bandit is thus specified by its reward process
$(R_{t,a})_{t\in\mathbb N,\,a\in\mathcal A}$.
Algorithms such as Thompson sampling and UCB, however, use a model in
which each reward is a latent mean that changes over time plus noise.

\begin{definition}[Latent and independent-noise
decompositions]\label{def:latent}
A \emph{latent decomposition} of a bandit is
a pair of processes $(\theta_{t,a})$ and
$(\varepsilon_{t,a})$, the \emph{latent mean}
and the \emph{noise}, such that for all
$t\in\mathbb N$ and $a\in\mathcal A$,
\[
R_{t,a}=\theta_{t,a}+\varepsilon_{t,a},
\qquad
\mathbb E[\varepsilon_{t,a}\mid\theta_{t,a}]=0,
\]
and, conditionally on $\theta_{t,a}$, the
noise $\varepsilon_{t,a}$ is independent of
the collection of all other latent means and
noise terms, and its conditional distribution
given $\theta_{t,a}$ is the same function of
$\theta_{t,a}$ for all $t$. It is an
\emph{independent-noise
decomposition} if, in addition, the noise
process is independent of the latent mean
process and, for each arm, the noise terms
are i.i.d.\ over time.
\end{definition}

Since
$\varepsilon_{t,a}=R_{t,a}-\theta_{t,a}$, the
latent mean determines the noise, so we often
refer to a latent decomposition by its latent
mean $(\theta_{t,a})$ alone.

An independent-noise decomposition is a
standard signal-plus-white-noise model in time
series analysis, and it suits
Gaussian rewards. It is too restrictive
for Bernoulli rewards, whose noise takes
the values $-\theta_{t,a}$ and
$1-\theta_{t,a}$ and thus depends on the latent mean.
Indeed, a Bernoulli variable is not the sum
of two independent non-constant variables, so
the only independent-noise decomposition of
an arm of a Bernoulli bandit is the trivial
one, $\theta_{t,a}=R_{t,a}$ and
$\varepsilon_{t,a}=0$, unless its rewards are
i.i.d., in which case $\theta_{t,a}=\mathbb E[R_{t,a}]$ is
the only other one.

We construct latent decompositions arm by
arm, independently across arms. For Gaussian
bandits, we consider independent-noise
decompositions unless stated otherwise.
Whenever we consider a single
arm, we drop the index $a$.

The \emph{noise variance} of a latent decomposition at time $t$ is
\[
c_t=\mathrm{Var}(\varepsilon_t)
=\mathbb E\big[\mathrm{Var}(\varepsilon_t\mid\theta_t)\big].
\]
The second equality holds because $\mathbb E[\varepsilon_t\mid\theta_t]=0$,
so both sides equal
$\mathbb E\big[\mathbb E[\varepsilon_t^2\mid\theta_t]\big]
=\mathbb E[\varepsilon_t^2]$. For an independent-noise decomposition, the
noise variance does not change over time, and we write $c_t=c$. For
Bernoulli rewards,
$\mathrm{Var}(\varepsilon_t\mid\theta_t)=\theta_t(1-\theta_t)$ depends
on the latent mean, and $c_t$ is its expectation, which can also vary
over time.

A policy selects an arm $A_t$ at each time $t$
as a function of the history
$H_t=(A_s,R_{s,A_s})_{s<t}$ and of private
randomization, which is independent of the
rewards, the latent means and the noise.

\section{The Rewards Need Not Determine the Decomposition}\label{sec:split}

We now show that the rewards need not by themselves determine the latent
decomposition: Gaussian and Bernoulli restless bandits alike typically
admit infinitely many.

Since the arms are independent and we construct decompositions
independently across arms, we focus on a single arm throughout this
section. Our results are stated in terms of the spectral
density of the rewards, the function $f$ on $[-\pi,\pi]$ with
\[
\mathrm{Cov}(R_t,R_{t+j})
=\frac{1}{2\pi}\int_{-\pi}^{\pi}
e^{ij\omega}f(\omega)\,d\omega
\]
for all $t$ and $j\in\{0,1,\dots\}$. It describes how the variance of the rewards is
spread over speeds of change, from slow ($|\omega|$ near $0$) to fast
($|\omega|$ near $\pi$).

\subsection{Gaussian Bandits: One Decomposition for Each Noise Variance up to the
Spectral Minimum}\label{sec:gauss-split}

\begin{theorem}[One decomposition for each noise variance;
\citealp{hillmer1982arima,bell1984issues}]
\label{thm:spectral}
Consider a Gaussian restless bandit with a
single arm whose rewards have spectral
density $f$. The noise variances of its
independent-noise decompositions form the
interval
\[
\big[0,\ \operatorname*{ess\,inf}_{\omega}
f(\omega)\big],
\]
and for each such noise variance the
decomposition is unique in distribution.
\end{theorem}

In the decomposition with noise variance $c$,
the noise $(\varepsilon_t)$ is i.i.d.\
$\mathcal N(0,c)$, and the latent mean
$(\theta_t)$ is a Gaussian process with
$\mathbb E[\theta_t]=\mathbb E[R_t]$ and
spectral density $f(\omega)-c$.
Whenever
$\operatorname{ess\,inf}_\omega f(\omega)>0$,
as is the case for the AR(1) arm below,
the noise variance can take any value in an
interval of positive length. Only when
$\operatorname{ess\,inf}_\omega f(\omega)=0$
is the decomposition unique, with
$\theta_t=R_t$.

\paragraph{AR(1) bandits.}
A commonly used decomposition has a latent
mean that follows a stationary AR(1) process:
\[
\theta_{t+1}-\mu=\gamma\,(\theta_t-\mu)
+\eta_{t+1},
\qquad
R_t=\theta_t+\varepsilon_t,
\]
with $\mu\in\mathbb R$, $\gamma\in[0,1)$,
$\eta_t\sim\mathcal N(0,\sigma_\eta^2)$ and
$\varepsilon_t\sim\mathcal N(0,
\sigma_\varepsilon^2)$ independent, and
$\theta_1\sim\mathcal N\big(\mu,
\frac{\sigma_\eta^2}{1-\gamma^2}\big)$. We
call $(\theta_t)$, $(\varepsilon_t)$ the
AR(1) decomposition. Here, stationarity refers
to the stochastic process, not to the bandit: in a restless bandit, the
latent mean can follow a stationary process and still change over time.

The AR(1) decomposition, which may have
generated the rewards, need not have the
largest or the smallest noise variance among
the decompositions of the arm.

\begin{corollary}[Noise variances of an AR(1) arm]\label{cor:ar1}
The noise variances of the independent-noise
decompositions of an AR(1) arm form the
interval
\[
\Big[0,\ \sigma_\varepsilon^2
+\frac{\sigma_\eta^2}{(1+\gamma)^2}\Big].
\]
If $\sigma_\varepsilon^2>0$ and
$\sigma_\eta^2>0$, the noise variance
$\sigma_\varepsilon^2$ of the AR(1)
decomposition lies in the interior of this
interval.
\end{corollary}

The corollary shows that, even without
observation noise ($\sigma_\varepsilon^2=0$),
the arm has decompositions with noise
variance up to
$\sigma_\eta^2/(1+\gamma)^2$, a third of the
reward variance for $\gamma=0.5$; and even
with a constant latent mean
($\sigma_\eta^2=0$), it has the
decomposition $\theta_t=R_t$, without noise.
Within the AR(1) class, the decomposition is
identified: if $\gamma>0$ and
$\sigma_\eta^2>0$, the autocovariances of the
rewards at lags $0$, $1$ and $2$ determine
$\gamma$, $\sigma_\eta^2$ and
$\sigma_\varepsilon^2$. This is no longer
true once the latent mean is allowed to follow
other Gaussian processes.

The following example illustrates this.

\begin{figure}[t]
\centering
\begin{subfigure}[b]{0.485\textwidth}
\centering
\includegraphics[width=\linewidth]{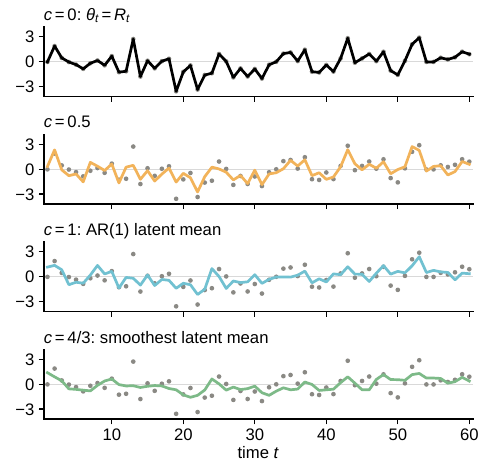}
\caption{Gaussian bandit}
\end{subfigure}\hfill
\begin{subfigure}[b]{0.485\textwidth}
\centering
\includegraphics[width=\linewidth]{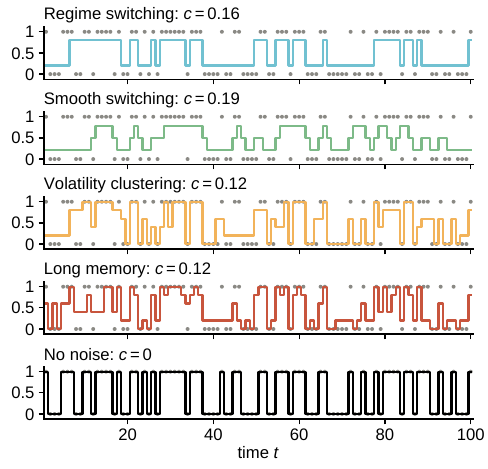}
\caption{Bernoulli bandit}
\end{subfigure}
\caption{Four independent-noise decompositions of a Gaussian reward
path in Example~\ref{ex:ar1} and five latent decompositions of a
Bernoulli reward path in Example~\ref{ex:switch}. Within each panel, the
gray dots show the same rewards in every row. Each line traces the latent
mean $\theta_t$ under one decomposition, labeled with its noise variance
$c$.}
\label{fig:paths}
\end{figure}

\begin{example}[Four decompositions of an
AR(1) arm]\label{ex:ar1}
Consider an arm whose latent mean follows an
AR(1) process with $\mu=0$, $\gamma=0.5$,
$\sigma_\eta^2=0.75$ and
$\sigma_\varepsilon^2=1$. By
Corollary~\ref{cor:ar1}, the maximum noise
variance is $4/3$.
Figure~\ref{fig:paths}(a) shows four
decompositions of one reward path. In each,
the latent mean satisfies
\[
\theta_{t+1}-\mu=\gamma\,(\theta_t-\mu)
+\zeta_{t+1}+\phi\,\zeta_t
\]
for i.i.d.\ Gaussian $\zeta_t$ and some
$\phi\in[-1,1]$:
\begin{itemize}
\item $c=0$: $\theta_t=R_t$, with
$\phi\approx-0.27$;
\item $c=0.5$: $\phi\approx-0.19$;
\item $c=1$: the AR(1) decomposition,
$\phi=0$;
\item $c=4/3$: the smoothest latent mean,
$\phi=1$.
\end{itemize}
\end{example}

\subsection{Bernoulli Bandits: The Noise Variance No Longer Determines the
Decomposition}\label{sec:bern}

A Bernoulli restless bandit also typically
has a continuum of latent decompositions.
Crucially, whereas the noise variance of an
independent-noise decomposition is a constant
$c$, the noise variance $c_t$ of a Bernoulli
decomposition can vary over time. We first
consider decompositions with $c_t=c$ for all
$t$.

\begin{proposition}[Bernoulli noise variances form an
interval]\label{prop:bern-general}
Consider a Bernoulli restless bandit with a
single arm whose rewards have spectral density
$f$. Among its latent decompositions with
$c_t=c$ for all $t$, the noise variances $c$
form an interval with endpoints
\[
0\quad\text{and}\quad
c^\ast\le\operatorname*{ess\,inf}_{\omega}
f(\omega).
\]
If $c^\ast>0$, the arm also has latent
decompositions whose noise variance $c_t$ varies
over time.
\end{proposition}

Lower noise variances are obtained by moving
noise into the latent mean: given a
decomposition with noise variance $c$ and some
$\lambda\in[0,1]$, set, independently at each
time, $\theta'_t=R_t$ with probability
$\lambda$ and $\theta'_t=\theta_t$ otherwise.
The noise variance becomes $(1-\lambda)\,c$.
Applied to regime switching in
Example~\ref{ex:switch} below, this
construction moves from regime switching
($\lambda=0$) to the decomposition without
noise ($\lambda=1$); we call this family
mixing and return to it in
Section~\ref{sec:bern-ts-explore}.
Proofs are in Appendix~\ref{app:proofs}.

The following example shows how different the
decompositions of a single Bernoulli arm can
be, even when they have the same noise
variance.
\begin{example}[Five decompositions of a
two-state Bernoulli arm]\label{ex:switch}
Consider a Bernoulli arm that switches between
two hidden states, low and high, with success
probability $s_t\in\{0.2,0.8\}$. The state starts
uniformly at random, and each period, with
probability $0.5$, it is redrawn uniformly at
random. Consider five latent decompositions,
shown on one reward path in
Figure~\ref{fig:paths}(b).
\begin{itemize}
\item \emph{Regime switching:}
$\theta_t=s_t$. The noise variance is $0.16$.
\item \emph{Smooth switching:}
$\theta_t=\frac12+\frac{\sqrt2}{10}
(e_t+e_{t+1})$, where the signs
$e_t\in\{-1,1\}$ evolve like the state: they
start uniformly at random and, each period,
with probability $0.5$, are redrawn uniformly
at random. The noise variance is $0.19$.
\item \emph{Volatility clustering:}
independently of the state, each period is
calm or volatile. The first period is either
with probability $\frac12$, and each later
period differs in type from the previous one
with probability $0.1$. In calm periods,
$\theta_t=s_t$. In volatile periods,
$\theta_t$ is drawn afresh with mean $s_t$:
when $s_t=0.2$, it is $0$ with probability
$\frac23$ and $0.6$ otherwise; when
$s_t=0.8$, it is $1$ with probability
$\frac23$ and $0.4$ otherwise. The noise
variance is $0.12$.
\item \emph{Long memory:} as in volatility
clustering, except that calm and volatile
spells alternate, with i.i.d.\ lengths $D$
satisfying $\mathbb P(D\ge k)=k^{-3/2}$. The
first period is again calm or volatile with
probability $\frac12$ each, and the length of
the first spell is drawn so that the process
is stationary. The noise variance is $0.12$.
\item \emph{No noise:} $\theta_t=R_t$. The
noise variance is $0$.
\end{itemize}
\end{example}

\paragraph{Regime switching need not maximize
or minimize the noise variance.}
All five decompositions generate the same
rewards (Appendix~\ref{app:proofs}). Smooth
switching attains the largest possible noise
variance, $0.19$, which is the minimum of the
spectral density of the rewards, and the
no-noise decomposition attains the smallest. Regime switching, which
may have generated the rewards, attains
neither.

\paragraph{The noise variance does not
determine the decomposition.}
As we mentioned, unlike in Gaussian bandits,
decompositions with the same noise variance can
differ in Bernoulli bandits. Volatility clustering and long
memory both have noise variance $0.12$, and
even the same distribution of $\theta_t$ at each $t$,
yet their calm and volatile spells have
geometric lengths under volatility
clustering and heavy-tailed lengths under
long memory.

\paragraph{Volatile spells can have
heavy-tailed lengths.}
Under long memory, the lengths $D$ of calm
and volatile spells have a finite mean but
an infinite variance. The probability that $k$ consecutive
periods are all volatile decays only like
$k^{-1/2}$. Yet the latent mean has the same
autocovariances as the rewards at all nonzero
lags, and these decay geometrically.

\paragraph{Rewards and noise variance do not
determine hidden Markov structure.}
In four of the five decompositions in
Example~\ref{ex:switch}, the latent mean is a
function of a finite-state stationary Markov
chain. Under regime switching and volatility
clustering, $\theta_t$ is itself a Markov
chain. Under both volatility clustering and
long memory, the value of $\theta_t$ reveals
whether the period is volatile. In any
finite-state hidden Markov representation, the
probability of $k$ consecutive volatile periods
would either have a geometric upper bound or
stay bounded away from zero. The $k^{-1/2}$
decay under long memory satisfies neither
condition, ruling out such a representation
(Appendix~\ref{app:lm-not-hmm}).
Since volatility clustering and long memory
have the same noise variance, even the reward
process and the noise variance together need
not determine whether the latent mean admits a
finite-state hidden Markov representation.

\section{What the Decomposition Changes}\label{sec:matter}

While Section~\ref{sec:split} shows that the rewards need not determine
how their variation is divided between volatility and stochasticity,
this section asks what the choice of decomposition changes.
Section~\ref{sec:measures} shows that it can change how much and how
often the latent mean changes. Section~\ref{sec:changes} shows that it
leaves the posterior mean of the latent mean unchanged, but can change
its posterior variance and shape. Section~\ref{sec:invisible} shows that
decompositions whose latent means evolve differently can give the same
posterior.

\subsection{Variation in the Latent Mean Depends on the
Decomposition}\label{sec:measures}

Measures of how much the latent mean changes depend on the decomposition. We
consider three: the expected squared change
$\mathbb E[(\theta_{t+1}-\theta_t)^2]$, the expected absolute change
$\mathbb E[|\theta_{t+1}-\theta_t|]$ and the probability of change
$\mathbb P(\theta_{t+1}\ne\theta_t)$.

\begin{theorem}[Variation in the latent mean depends on the
decomposition]\label{thm:measures}
Consider a restless bandit with a single arm. Every latent decomposition
satisfies, for every $t\in\mathbb N$,
\[
\mathbb E\big[(\theta_{t+1}-\theta_t)^2\big]
=\mathbb E\big[(R_{t+1}-R_t)^2\big]-c_t-c_{t+1}=:D_t .
\]
\begin{enumerate}
\item[(a)] For Gaussian rewards and an independent-noise decomposition,
if $\mathbb E[R_{t+1}]=\mathbb E[R_t]$, then
$\mathbb E[|\theta_{t+1}-\theta_t|]=\sqrt{2D_t/\pi}$. If also $D_t>0$,
then $\mathbb P(\theta_{t+1}\ne\theta_t)=1$.
\item[(b)] For Bernoulli rewards,
$D_t\le\mathbb E[|\theta_{t+1}-\theta_t|]\le\sqrt{D_t}$ and
$\mathbb P(\theta_{t+1}\ne\theta_t)\ge D_t$. Moreover, if some latent
decomposition $(\theta_t)$ has $\theta_t\in(0,1)$ for all $t$ almost
surely, then for every $\delta>0$ there exists a latent decomposition
$(\theta'_t)$ where $\mathbb P(\theta'_{t+1}\ne\theta'_t)=1$ for all
$t$ and whose noise variance differs from that of $(\theta_t)$ by at
most $\delta$ at every $t$.
\end{enumerate}
\end{theorem}

For Gaussian rewards with equal means at times $t$ and $t+1$ and an
independent-noise decomposition, Theorem~\ref{thm:measures} gives both
the expected squared change, $D_t$, and the expected absolute change,
$\sqrt{2D_t/\pi}$, and $D_t$ depends on the
decomposition only through its noise variance $c$. Such decompositions with
different noise variances therefore differ in both, while the latent
mean changes in every period whenever $D_t>0$.

For Bernoulli rewards, only the expected squared change is determined by
the noise variance; the other two measures are only bounded by it and
differ widely across the decompositions of Example~\ref{ex:switch}.
Table~\ref{tab:measures} shows that, across these five decompositions,
the expected absolute change decreases with the noise variance, but the
probability of change does not: it is lowest under
regime switching, and by Theorem~\ref{thm:measures}(b), a small
perturbation of regime switching, with almost the same noise variance,
makes the latent mean change in every period.

\begin{table}[t]
\caption{Measures of variation in the latent mean under the five
decompositions of Example~\ref{ex:switch}, which generate the same
rewards. For each, $D_t$ is the same across $t$. Without noise,
the lower bounds of Theorem~\ref{thm:measures}(b) hold with
equality.}
\label{tab:measures}
\vskip 0.1in
\centering
\small
\setlength{\tabcolsep}{3pt}
\begin{tabular}{lcccc}
\toprule
Decomposition & $c$ & $D_t$ & $\mathbb E[|\theta_{t+1}-\theta_t|]$
 & $\mathbb P(\theta_{t+1}\ne\theta_t)$\\
\midrule
Smooth switching & 0.19 & 0.03 & 0.11 & 0.38\\
Regime switching & 0.16 & 0.09 & 0.15 & 0.25\\
Volatility clustering & 0.12 & 0.17 & 0.27 & 0.48\\
Long memory & 0.12 & 0.17 & 0.29 & 0.64\\
No noise & 0 & 0.41 & 0.41 & 0.41\\
\bottomrule
\end{tabular}
\end{table}

Frequentist regret bounds for non-stationary bandits are stated in
terms of such measures of a fixed sequence of mean rewards, for example its total
variation \citep{besbes2014nonstationary} or its number of changes
\citep{garivier2011switching,auer2019adaptively}. Their Bayesian
counterparts, for a random latent mean, are based on the expected
absolute change and the probability of change that we just studied, and
therefore can depend on the decomposition.

\subsection{The Decomposition Changes Only the Posterior Variance and
Shape}\label{sec:changes}

We now turn to the posterior distribution of the latent mean. Every
decomposition of the same reward process gives the same posterior mean,
but the uncertainty about the latent mean can differ across
decompositions.

\begin{theorem}[What a decomposition changes about the
posterior]\label{thm:posterior}
Fix a bandit, a latent decomposition $(\theta_{t,a})$,
$(\varepsilon_{t,a})$, a policy and a time $t\in\mathbb N$, and let $H_t$ be the
history before time $t$.
\begin{enumerate}
\item[(a)] For every arm $a\in\mathcal A$,
\[
\begin{aligned}
\mathbb E[\theta_{t,a}\mid H_t]&=\mathbb E[R_{t,a}\mid H_t],\\
\mathrm{Var}(\theta_{t,a}\mid H_t)
&=\mathrm{Var}(R_{t,a}\mid H_t)-c_a(H_t),
\end{aligned}
\]
where
$c_a(H_t)=\mathbb E\big[\mathrm{Var}(\varepsilon_{t,a}\mid\theta_{t,a})
\mid H_t\big]$
is the conditional noise variance of arm $a$. For an independent-noise
decomposition, $c_a(H_t)=c_a$, the noise variance of arm $a$, for all
$t$ and $H_t$.
\item[(b)] For a Gaussian bandit with an independent-noise decomposition,
we have that, conditionally on $H_t$,
\[
\theta_{t,a}\sim\mathcal N\big(\mathbb E[R_{t,a}\mid H_t],\
\mathrm{Var}(R_{t,a}\mid H_t)-c_a\big),
\]
independently across arms.
\end{enumerate}
\end{theorem}

Thus every decomposition gives the same posterior mean, and its
posterior variance is the conditional variance of the reward given the
history minus the conditional noise variance. When the conditional noise
variance does not depend on the history, such as with independent noise,
it equals the noise variance of arm $a$ at time $t$,
$c_a(H_t)=c_{t,a}$.
When it does, its average over histories is still this noise variance,
$\mathbb E[c_a(H_t)]=c_{t,a}$. Hence decompositions with different noise
variances have different posterior variances after some histories. Proofs of the results in this section are in
Appendix~\ref{app:proofs}.

\paragraph{Which algorithms depend on the decomposition?}
The choice of decomposition affects algorithms that use the posterior mean and variance, or the shape of the posterior beyond
them. Algorithms that use only the posterior mean and variance depend
on the decomposition only through $c_a(H_t)$
(Theorem~\ref{thm:posterior}(a)). An example is the rule that selects
the arm with the largest index
$\mathbb E[\theta_{t,a}\mid H_t]+\beta\sqrt{\mathrm{Var}(\theta_{t,a}\mid H_t)}$
with $\beta\ge0$, the Bayesian form of an upper confidence bound
\citep{srinivas2010gaussian}; throughout, UCB refers to this rule.
Since our results compare decompositions at a fixed time, they also
hold if $\beta$ changes over time, as in GP-UCB
\citep{srinivas2010gaussian}. Algorithms that use the full posterior,
such as Thompson sampling, Bayes-UCB \citep{kaufmann2012} and
information-directed sampling \citep{russo2018learning}, can also
depend on the decomposition beyond $c_a(H_t)$, through the shape of the
posterior. By contrast, algorithms that depend on the history
only through the conditional distribution of future rewards are unaffected;
these include the Bayes-optimal policy, the greedy policy, knowledge
gradient \citep{frazier2008knowledge,ryzhov2012knowledge} and
Gittins-type indices \citep{gittins1979bandit,whittle1980multi}.
In Gaussian bandits with independent noise, the noise variances
determine the posterior, so both of the first two classes depend on the
decomposition only through $c_a$ (Section~\ref{sec:gauss-explore}). In
particular, Bayes-UCB with quantile level $\tfrac12\le q<1$ then
coincides with UCB with $\beta=\Phi^{-1}(q)$. In Bernoulli bandits, the two classes can differ
(Sections~\ref{sec:bern-explore} and~\ref{sec:bern-ts-explore}).

\subsection{Different Dynamics Can Give the Same Posterior}\label{sec:invisible}

The behavior of Thompson sampling and UCB at each time $t$ depends only
on the posterior distributions of the current latent means
$\theta_{t,a}$. Two decompositions with the same posterior after every
history therefore make the algorithms act identically, even if their
latent means evolve differently. Volatility clustering and long memory in
Example~\ref{ex:switch} are such a pair. In both, whether a period is
calm or volatile is independent of the state, and given the state, the
reward has success probability $s_t$ whether the period is calm or
volatile. The rewards therefore carry no information about the calm and
volatile periods, and the posterior of $\theta_t$ depends on them only
through the probability, $\tfrac12$ under both, that period $t$ is
volatile. Yet their calm and volatile spells have geometric and
heavy-tailed lengths, and their latent means differ between consecutive
periods with probabilities $0.48$ and $0.64$ (Table~\ref{tab:measures}).
Appendix~\ref{app:invisible} states this in general.

\section{How the Decomposition Changes Exploration}\label{sec:explore}

We now ask how the choice of decomposition changes exploration: first the direction in
which Thompson sampling and UCB respond (Section~\ref{sec:gauss-explore}),
then what is new in Bernoulli bandits
(Sections~\ref{sec:bern-explore} and~\ref{sec:bern-ts-explore}).
Throughout this section, Thompson sampling breaks ties uniformly at random.

\subsection{Thompson Sampling and UCB Respond in Opposite
Directions}\label{sec:gauss-explore}

We compare the two algorithms in the simplest case of two arms.

\paragraph{UCB.}
The posterior mean and variance of each arm determine its UCB index. So,
by Theorem~\ref{thm:posterior}(a), in every restless bandit the UCB
index of arm $a$ is
\[
\mathbb E[R_{t,a}\mid H_t]
+\beta\sqrt{\mathrm{Var}(R_{t,a}\mid H_t)-c_a(H_t)},
\]
with $c_a(H_t)=c_a$ for independent noise.

\paragraph{Thompson sampling.}
Thompson sampling can depend on the posterior beyond its mean and
variance. In a Gaussian bandit with independent noise, however, the
posterior is Gaussian under every decomposition: by
Theorem~\ref{thm:posterior}(b),
$\theta_{t,a}\mid H_t\sim\mathcal N\big(\mathbb E[R_{t,a}\mid H_t],\
\mathrm{Var}(R_{t,a}\mid H_t)-c_a\big)$, independently across arms. The
decomposition thus affects Thompson sampling only through the noise
variances $c_1$ and $c_2$. Thompson sampling draws one sample from each
posterior and selects the arm with the larger one. When the two
posterior means differ and
$\sum_a\big(\mathrm{Var}(R_{t,a}\mid H_t)-c_a\big)>0$, it therefore
selects the arm with the smaller posterior mean with probability
\[
\Phi\left(-\frac{\big|\mathbb E[R_{t,1}\mid H_t]
-\mathbb E[R_{t,2}\mid H_t]\big|}
{\sqrt{\sum_{a=1}^{2}\big(\mathrm{Var}(R_{t,a}\mid H_t)-c_a\big)}}
\right).
\]
These formulas give the direction in which each algorithm responds to
a change of decomposition.

\begin{corollary}[Thompson sampling and UCB with two
arms]\label{cor:ts-ucb}
Fix a restless bandit with two arms, a policy, a time $t\in\mathbb N$ and a history
$H_t$, and compare latent decompositions.
\begin{enumerate}
\item[(a)] If the bandit is Gaussian and the decompositions have
independent noise with noise variances $c_1,c_2$, the probability that
Thompson sampling selects the arm with the smaller
$\mathbb E[R_{t,a}\mid H_t]$ is strictly decreasing in each $c_a$,
provided the two predictions differ and
$\sum_a\big(\mathrm{Var}(R_{t,a}\mid H_t)-c_a\big)>0$.
\item[(b)] Whether UCB selects a given arm is weakly decreasing in that
arm's $c_a(H_t)$ and weakly increasing in the other arm's. If
$c_1(H_t)=c_2(H_t)=c$, whether it selects the arm with the smaller
$\mathbb E[R_{t,a}\mid H_t]$ is weakly increasing in $c$.
\end{enumerate}
\end{corollary}

If we view selecting the arm with the smaller predicted reward as
exploration, Thompson sampling explores less when the noise variance of
either arm increases, whereas UCB explores weakly less when the noise
variance of the arm with the smaller predicted reward increases, but
weakly more when that of the other arm increases.

Now suppose that the two arms have the same noise variance,
$c_1=c_2=c$. A decomposition with a smaller $c$ raises both posterior
variances by the same amount. Their sum increases, so, by the formula
above, Thompson sampling explores more. UCB, by contrast, compares
standard deviations, and the same increase in variance raises the
smaller standard deviation by more. This narrows the gap between the two
bonuses, so UCB explores weakly less and acts more greedily.

\subsection{Bernoulli Bandits: UCB Sees Only the Conditional Noise
Variance}\label{sec:bern-explore}

Bernoulli bandits differ from Gaussian bandits in two ways: the
conditional noise variance
$c_a(H_t)
=\mathbb E\big[\mathrm{Var}(\varepsilon_{t,a}\mid\theta_{t,a})\mid H_t\big]
=\mathbb E\big[\mathrm{Var}(R_{t,a}\mid\theta_{t,a})\mid H_t\big]
=\mathbb E[\theta_{t,a}(1-\theta_{t,a})\mid H_t]$
can vary with time and history, and the posterior is not determined by its mean and
variance, so changing the decomposition
can also change its shape. UCB sees only the first
(Corollary~\ref{cor:ts-ucb}(b)); Thompson sampling also sees the second
(Section~\ref{sec:bern-ts-explore}).

When the conditional noise variances do not depend on the history, UCB
therefore depends on the decomposition exactly as in a Gaussian bandit,
through the noise variances $c_a$. This holds for all five decompositions
of Example~\ref{ex:switch}.
For example, under regime switching the latent mean is $0.2$ or $0.8$,
and $\theta_t(1-\theta_t)=0.16$ in both cases, so $c(H_t)=0.16$
whatever the history says about the state. For a similar reason, the
other four have conditional noise variances $0.19$, $0.12$, $0.12$ and $0$
after every history (Appendix~\ref{app:cond-noise}).

As the following example shows, even when the noise variance $c$ does not
vary over time, the conditional noise variances can depend on the
history, and the noise variance alone need not determine UCB.

\begin{example}[Two decompositions with the same noise
variance]\label{ex:d1d2}
Recall that under regime switching in Example~\ref{ex:switch}, the
latent mean is the state $s_t\in\{0.2,0.8\}$, so
$\theta_t(1-\theta_t)=0.16$ in both states. Let D1 and D2 be obtained
from it by shifting the latent mean by $\zeta_t=\pm0.1$, with
probability $\tfrac12$ each, in the low state only (D1) and in the high
state only (D2). For a state $s$ and a shift $\zeta$ with mean zero,
$\mathbb E[(s+\zeta)(1-s-\zeta)]=s(1-s)-\mathbb E[\zeta^2]$, so the
shift lowers $\theta_t(1-\theta_t)$ in expectation by $0.01$ in the
state where it applies. Given the state, the shift at time $t$ is
independent of the history, so, with $q_t=\mathbb P(s_t=0.8\mid H_t)$,
\[
\begin{aligned}
c^{\mathrm{D1}}(H_t)
&=\mathbb E[\theta_t(1-\theta_t)\mid H_t]
=0.16-0.01\,\mathbb P(s_t=0.2\mid H_t)
=0.16-0.01\,(1-q_t),
\end{aligned}
\]
and likewise
\[
\begin{aligned}
c^{\mathrm{D2}}(H_t)
&=0.16-0.01\,\mathbb P(s_t=0.8\mid H_t)
=0.16-0.01\,q_t .
\end{aligned}
\]
Each state has probability $\tfrac12$, so $\mathbb E[q_t]=\tfrac12$
and both have noise variance
$\mathbb E[c^{\mathrm{D1}}(H_t)]=\mathbb E[c^{\mathrm{D2}}(H_t)]=0.155$.
\end{example}

After a history that makes the high state more likely, $q_t>\tfrac12$,
D1 has a higher conditional noise variance than D2, so for $\beta>0$, UCB
gives the arm a smaller index under D1 than under D2, although both
decompositions have noise variance $0.155$. Now consider a bandit with two
independent copies of this arm, with both arms under D1 or both under
D2. UCB can select different arms in the two cases. Thompson sampling
selects each arm with the same probability in both, after every
history, because neither shift reverses the order of a high-state and a
low-state sample. In this bandit, D1 and D2 thus change UCB but not
Thompson sampling; the proofs are in Appendix~\ref{app:table2}.

\subsection{Bernoulli Bandits: Thompson Sampling Can Stay
Unchanged}\label{sec:bern-ts-explore}

In a Gaussian bandit with two arms, lowering the posterior variance of
either arm makes Thompson sampling explore less. That is, Thompson
sampling becomes less likely to select the arm with the smaller
posterior mean whenever the two posterior means differ. In a Bernoulli
bandit, it need not. In Example~\ref{ex:d1d2}, for instance, shifting the
latent mean changes the posterior variance, but a high-state sample still
always exceeds a low-state sample, so Thompson sampling does not change.

We now look beyond this example. Since the noise variance of a Bernoulli
bandit does not determine the decomposition, as shown in
Section~\ref{sec:bern}, we compare decompositions along
two sequences that lower the noise variance step by step. Both perturb the
latent mean by mean-zero amounts, independently across $t$, so each is
again a latent decomposition of the same bandit
(Appendix~\ref{app:spread}).

We define them for two-state arms like the one in
Example~\ref{ex:switch}, and prove the claims below in
Appendix~\ref{app:two-seq}. Fix $0<l<\tfrac12$. A \emph{two-state arm} has
a state $s_t\in\{l,1-l\}$, and given the states,
$R_t\sim\mathrm{Bernoulli}(s_t)$ independently across $t$. Its
regime-switching decomposition $\theta_t=s_t$ has noise variance $l(1-l)$.
\begin{itemize}
\item \emph{Mixing}, parameterized by $\lambda\in[0,1]$: as in
Section~\ref{sec:bern}, $\theta'_t=R_t$ with probability $\lambda$, and
$\theta'_t=s_t$ otherwise, independently across $t$. The noise variance is
$(1-\lambda)\,l(1-l)$. Mixing can reverse the order of the two states:
an arm in state $l$ can have $\theta'_t=1$ while an arm in state $1-l$
has $\theta'_t=0$.
\item \emph{Shift}, parameterized by $\kappa\in[0,l]$:
$\theta'_t=s_t\pm\kappa$ with probability $\tfrac12$ each, independently
across $t$. The noise variance is $l(1-l)-\kappa^2$. For two arms shifted
by $\kappa_1$ and $\kappa_2$, if $\kappa_1+\kappa_2<1-2l$, then an arm
in state $1-l$ always has a larger latent mean than an arm in state
$l$.
\end{itemize}
In a bandit with two independent two-state arms, the decompositions of
different arms use independent randomness.
Along mixing with a common $\lambda$, Thompson sampling responds as in a
Gaussian bandit; along the shift, it does not respond at all as long as
the shifts are small enough.

\begin{theorem}[Thompson sampling in Bernoulli bandits]\label{prop:bern-ts}
Fix a Bernoulli restless bandit with two independent two-state
arms, a policy and a time $t\in\mathbb N$, let
$q_{t,a}=\mathbb P(s_{t,a}=1-l\mid H_t)$, and let Thompson sampling
break ties uniformly at random.
\begin{enumerate}
\item[(a)] Along the mixing sequence, if both arms have the same noise
variance $c$, the probability that Thompson sampling selects the arm with
the smaller $\mathbb E[R_{t,a}\mid H_t]$ is strictly decreasing in $c$
whenever $q_{t,1}\ne q_{t,2}$.
\item[(b)] Along the shift sequence, if arm $a$ is shifted by
$\kappa_a\in[0,l]$ for $a=1,2$, with $\kappa_1+\kappa_2<1-2l$, the
probability that Thompson sampling selects each arm does not change with
$\kappa_1,\kappa_2$.
\end{enumerate}
\end{theorem}

To see why, note that a Thompson sample can be drawn by first drawing a
state from its posterior and then a latent mean. When the two sampled
states agree, each arm is selected with probability $\tfrac12$ under both
families, by symmetry and because ties are broken uniformly at random.
When they differ, the high-state sample
always wins under the shift, as it does without any perturbation, so
the choice probabilities do not change. Under mixing, the arm
with the low sampled state is selected with probability zero when
$\lambda=0$ and with positive probability when $\lambda>0$. This
probability grows in
$\lambda$ and decreases in the noise variance, and moves the choice
probabilities toward $\tfrac12$.

As we discussed in Section~\ref{sec:bern}, a Bernoulli bandit can admit multiple
decompositions with the same noise variance. At time $t$, they can differ
only through the conditional noise variance, which UCB sees, through the
shape of the posterior, which Thompson sampling sees, or through
dynamics of the latent mean that leave the posterior unchanged, which
neither sees.

In Bernoulli bandits, all four cases can occur, even among decompositions
with the same noise variance: the choice of decomposition can
change the behavior of UCB
alone, Thompson sampling alone, both, or neither.
Table~\ref{tab:same-noise} gives an example of each for the arm in
Example~\ref{ex:switch}. In each pair, both arms are decomposed in the
same way, independently of each other. In each pair marked
``same $c$'', both decompositions have the same noise variance at every
$t$: $0.12$ in the upper left cell and $0.155$ in the others, with
$\lambda=\tfrac1{32}$ for mixing and $\kappa=\sqrt{0.005}$ for the
shift. Proofs are in Appendix~\ref{app:table2}.

\begin{table}[t]
\caption{Pairs of decompositions of the arm in
Example~\ref{ex:switch}, classified by whether UCB and Thompson
sampling (TS) select arms with the same probabilities after every
history (for UCB, for every $\beta$).}
\label{tab:same-noise}
\vskip 0.1in
\centering
\small
\begin{tabular}{>{\raggedright\arraybackslash}p{2.2cm}
>{\raggedright\arraybackslash}p{5.6cm}
>{\raggedright\arraybackslash}p{5.6cm}}
\toprule
 & TS same & TS different\\
\midrule
UCB same & volatility clustering vs.\ long memory
(same $c$; Sec.~\ref{sec:invisible}) & mixing vs.\ shift (same $c$, with
$c_a(H_t)=c$ after every history; App.~\ref{app:table2},
Thm.~\ref{prop:bern-ts}, Cor.~\ref{cor:ts-ucb}(b))\\
\addlinespace
UCB\newline different & D1 vs.\ D2 (same $c$; Ex.~\ref{ex:d1d2}); shift with different
$\kappa$ (different $c$; Thm.~\ref{prop:bern-ts}(b)) & D1 vs.\ mixing
(same $c$; App.~\ref{app:table2}); mixing with different $\lambda$ (different $c$;
Thm.~\ref{prop:bern-ts}(a))\\
\bottomrule
\end{tabular}
\end{table}

In a Gaussian bandit, by contrast, the noise variance determines the
decomposition (Theorem~\ref{thm:spectral}), so decompositions with the
same noise variance fall only in the upper left cell. With two arms, two
decompositions fall in the right column if their sums $c_1+c_2$ differ
and, at some time, the two posterior means differ with positive
probability.

\section{What the Decomposition Means for Studies of Human Exploration}\label{sec:observer}

In Section~\ref{sec:explore}, we fixed the exploration rule, Thompson
sampling or UCB, and asked how the decomposition affects behavior. In studies
of human exploration, the exploration rule itself is often what
researchers seek to infer. Can we infer how a learner
explores from the learner's actions and rewards? We show that even if
we know the entire distribution of the rewards, different exploration
rules under different decompositions can be observationally equivalent.

Drawing on the literature on human exploration
\citep{daw2006cortical,wilson2014humans,speekenbrink2015uncertainty,%
gershman2018deconstructing,gershman2019uncertainty,%
schulz2019algorithmic,tomov2020dissociable,dubois2021human,%
fan2023trait}, we consider three exploration rules.
Fix a latent decomposition, a time $t$ and a history $H_t$, and write
\[
  m_{t,a}=\mathbb E[R_{t,a}\mid H_t],
  \qquad
  \sigma_{t,a}^2=\operatorname{Var}(\theta_{t,a}\mid H_t).
\]
Let the $Z_a$ be independent standard normal variables, drawn afresh at
each time $t$ and independent of all other variables. Each rule selects the arm with the highest score,
breaking ties uniformly at random.

\begin{itemize}
\item \emph{Random exploration with decision noise.}
The learner adds independent noise to the expected reward of each arm,
giving the score $m_{t,a}+\nu_a Z_a$ with $\nu_a\geq 0$.
\item \emph{Uncertainty-based random exploration.}
The learner uses Thompson sampling, giving each arm a score
$\tilde\theta_{t,a}$ drawn from the posterior of $\theta_{t,a}$,
independently across arms.
\item \emph{Directed exploration.}
The learner uses UCB, adding an uncertainty bonus to the expected
reward of each arm, giving the score $m_{t,a}+\beta\sigma_{t,a}$ with
$\beta\geq 0$.
\end{itemize}

These forms of exploration can be combined. For example, a learner can
add decision noise or an uncertainty bonus to each Thompson sample.
We call two pairs of a latent decomposition and a (possibly composite)
exploration rule \emph{observationally equivalent} if they induce the
same joint distribution of actions and observed rewards at every
horizon.

We begin by showing that in Gaussian bandits, the reward process need not
determine how much of a learner's random exploration is attributed to uncertainty and
how much to decision noise. This is a direct corollary of
Theorem~\ref{thm:posterior}(b).

\begin{corollary}[Non-identifiability of two sources of random
exploration]\label{thm:observer}
Consider a Gaussian restless bandit with independent arms and two
independent-noise decompositions with noise variances $c_a$ and $c'_a$.
Let $\nu_a,\nu'_a\geq 0$ satisfy
$c_a-\nu_a^2=c'_a-(\nu'_a)^2$ for each arm $a\in\mathcal A$. The following two rules are observationally equivalent.
\begin{enumerate}
\item[(a)] Uncertainty-based random exploration under the first
decomposition, with decision noise $\nu_a Z_a$ added to the sample of each
arm $a$.
\item[(b)] The same under the second decomposition, with decision noise
$\nu'_a Z_a$.
\end{enumerate}
\end{corollary}

In particular, if $c'_a\geq c_a$ for every arm, Thompson sampling alone
under the first decomposition is observationally equivalent to Thompson
sampling under the second with decision noise of variance $c'_a-c_a$
added to each sample. The added noise exactly offsets the reduction in
posterior variance under the second decomposition. The proof is in
Appendix~\ref{app:observer}.

Since the possible noise variances for a given Gaussian reward process form
an interval by Theorem~\ref{thm:spectral}, a continuum of exploration rules,
each paired with a different decomposition, can be observationally
equivalent. The joint distribution of actions and observed rewards depends
on $c_a$ and $\nu_a^2$ only through their difference $c_a-\nu_a^2$ for each
arm $a$. Thus, how much of a learner's random exploration is attributable
to uncertainty and how much to decision noise need not be identifiable. For
example, the behavior of a learner who uses Thompson sampling without any
decision noise is indistinguishable from Thompson sampling under a different
decomposition with independent Gaussian decision noise of variance $\nu^2$
added to each sample, for every $\nu>0$ such that $c_a+\nu^2$ is a possible noise variance for each arm $a$.

A change of decomposition can also make random exploration look like directed
exploration. In a Gaussian bandit with two arms, under every
independent-noise decomposition, Thompson sampling, with or without
decision noise, selects the arm with the higher posterior mean with
probability at least $1/2$, and each arm with probability $1/2$ when the two
posterior means are equal. A positive uncertainty bonus, however, can make
the arm with the lower posterior mean more likely to be selected if it has
the higher posterior variance. In a Bernoulli bandit, by contrast, Thompson
sampling alone can favor the more uncertain arm even when it has the lower
posterior mean. Moreover, it can be observationally equivalent to Thompson
sampling with an uncertainty bonus under another decomposition that
preserves the posterior mean and variance of each arm's latent mean.

\begin{theorem}[Non-identifiability of random and directed
exploration]\label{thm:directed}
There exists a Bernoulli restless bandit with two independent arms
and two latent decompositions that agree on each arm's
posterior mean and variance after every history, under which the following two
rules are observationally equivalent.
\begin{enumerate}
\item[(a)] Uncertainty-based random exploration under the first
decomposition.
\item[(b)] Uncertainty-based random exploration under the second
decomposition, with directed exploration adding an uncertainty bonus of
$\frac12\sigma_{t,a}$ to the sample of each arm $a$.
\end{enumerate}
Moreover, under the second decomposition, this bonus changes the
probability of selecting each arm after every history.
\end{theorem}

The detailed construction is in Appendix~\ref{app:observer-kind}. Arm~2 has a
known success probability of $0.5$. Arm~1 has a low state, in which its
latent mean is $0.3$, and a high state, in which its latent mean is
$0.55$ or $0.75$ under the first decomposition and $0.65$ or $0.45$
under the second, with probabilities $3/4$ and $1/4$ in each case.

To generate a Thompson sample for arm~1, first draw a state from its
posterior and then draw a latent mean conditional on that state. Under the
first decomposition, the sample exceeds $0.5$ exactly when the drawn state
is high. Under the second, the bonus lifts the draw of $0.45$, but no
low-state draw, above $0.5$. Both rules therefore select arm~1 exactly when
the drawn state is high. We further show that the same holds if the bonus
$\frac12\sigma_{t,a}$ is replaced by $\beta\sigma_{t,a}$ for any
$\beta\in[0.4,1.2]$.

Initially, both arms have posterior mean $0.5$, yet both rules select arm~1
with probability $2/3$, whereas rule~(b) without the bonus selects it with
probability $1/2$. After a failure on the first pull of arm~1, its posterior
mean falls to $0.49$, below that of arm~2, yet both rules still select it
with probability $19/30$. Thus, Thompson sampling alone can favor the
more uncertain arm when the two posterior means are equal, and even when
the more uncertain arm has the lower posterior mean, which is impossible
in a two-armed Gaussian bandit with independent noise.

The same equivalence holds in the example of
Table~\ref{tab:three-bernoulli-decompositions}, in which arm~1 is the
two-state arm of Example~\ref{ex:switch} and arm~2 has a known success
probability of $0.7$. Volatility clustering, long memory and
Spread~E agree on each arm's
posterior mean and variance after every
history, and Thompson sampling alone under volatility clustering or
long memory is observationally equivalent to Thompson sampling under
Spread~E with the uncertainty bonus $\tfrac12\sigma_{t,a}$. The
construction of Spread~E and the proof are in Appendix~\ref{app:table1}.

\section{Concluding Remarks}\label{sec:discussion}

In restless bandits, the reward process need not determine how reward
variability is divided between volatility and stochasticity, and no amount
of reward data can distinguish between decompositions of the same reward
process. Across these decompositions, the latent mean can differ in how
much and how often it changes, and its posterior can differ in variance
and shape, even though its posterior mean is the same. These differences
in posterior beliefs can lead Thompson sampling and UCB to behave
differently under different decompositions of the same reward process.
Conversely, different exploration rules paired with different
decompositions can induce the same joint distribution of actions and
observed rewards. Thus, in studies of human exploration, actions and
observed rewards alone need not identify a learner's exploration rule,
even when the learner's beliefs about the reward process are correct.

\clearpage
\appendix

\section{Technical Proofs}\label{app:proofs}

\subsection{A bound on the noise variance}

\begin{lemma}\label{prop:bound}
Consider a restless bandit with a single arm whose rewards have
spectral density $f$. Every latent decomposition satisfies
\[
\inf_t c_t\le\operatorname*{ess\,inf}_{\omega}f(\omega).
\]
\end{lemma}

For independent-noise decompositions, this is the classical bound of
\citet{hillmer1982arima} and \citet{bell1984issues}; since it uses only
second moments, it holds for Gaussian and Bernoulli restless bandits
alike.

\begin{proof}
Let $(\theta_t)$, $(\varepsilon_t)$ be a latent decomposition, so that
$R_t=\theta_t+\varepsilon_t$. By the mean-zero condition in
Definition~\ref{def:latent}, $\theta_t=\mathbb E[R_t\mid\theta_t]$.
Since $R_t$ has a finite second moment, so does $\theta_t$, and hence so
does $\varepsilon_t=R_t-\theta_t$. For all $s$ and $t$,
\[
\begin{aligned}
\mathrm{Cov}(R_s,R_t)
&=\mathrm{Cov}(\theta_s+\varepsilon_s,\ \theta_t+\varepsilon_t)\\
&=\mathrm{Cov}(\theta_s,\theta_t)+\mathrm{Cov}(\theta_s,\varepsilon_t)
+\mathrm{Cov}(\varepsilon_s,\theta_t)+\mathrm{Cov}(\varepsilon_s,\varepsilon_t).
\end{aligned}
\]

The mean-zero condition gives $\mathbb E[\varepsilon_t]=0$ and
$\mathbb E[\theta_t\varepsilon_t]
=\mathbb E\big[\theta_t\,\mathbb E[\varepsilon_t\mid\theta_t]\big]=0$,
so $\mathrm{Cov}(\theta_t,\varepsilon_t)=0$. It also gives
$\mathrm{Cov}(\varepsilon_t,\varepsilon_t)=\mathbb E[\varepsilon_t^2]
=\mathbb E\big[\mathbb E[\varepsilon_t^2\mid\theta_t]\big]
=\mathbb E\big[\mathrm{Var}(\varepsilon_t\mid\theta_t)\big]=c_t$,
where $c_t$ is the noise variance at time $t$.

For $s\ne t$, the conditional independence in
Definition~\ref{def:latent} and the mean-zero condition give
$\mathbb E[\varepsilon_t\mid\theta_t,\theta_s,\varepsilon_s]
=\mathbb E[\varepsilon_t\mid\theta_t]=0$. We then obtain
$\mathbb E[\theta_s\varepsilon_t]
=\mathbb E\big[\theta_s\,\mathbb E[\varepsilon_t\mid\theta_t,
\theta_s,\varepsilon_s]\big]=0$
and, in the same way, $\mathbb E[\varepsilon_s\varepsilon_t]=0$. Since
$\mathbb E[\varepsilon_t]=0$, it follows that
$\mathrm{Cov}(\theta_s,\varepsilon_t)=0$ and
$\mathrm{Cov}(\varepsilon_s,\varepsilon_t)=0$. Exchanging $s$ and $t$
gives $\mathrm{Cov}(\varepsilon_s,\theta_t)=0$.

Hence, for all $s$ and $t$,
\begin{equation}\label{eq:lemma-cov}
\mathrm{Cov}(\theta_s,\theta_t)
=\mathrm{Cov}(R_s,R_t)-c_t\,\mathbf 1\{s=t\}.
\end{equation}

Let $n\in\mathbb N$ and $\omega_0\in[-\pi,\pi]$, and let
$z_t=e^{-it\omega_0}$, with complex conjugate $\overline{z_t}$. The
covariance matrix of $(\theta_1,\dots,\theta_n)$ is positive
semidefinite and $|z_t|=1$, so
\[
0\le\sum_{s,t=1}^n\overline{z_s}\,z_t\,\mathrm{Cov}(\theta_s,\theta_t)
=\sum_{s,t=1}^n\overline{z_s}\,z_t\,\mathrm{Cov}(R_s,R_t)-\sum_{t=1}^nc_t .
\]
Since $\sum_{t=1}^nc_t\ge n\inf_tc_t$ and
$\overline{z_s}\,z_t=e^{-i(t-s)\omega_0}$, this gives
\[
n\inf_tc_t\le\sum_{s,t=1}^ne^{-i(t-s)\omega_0}\,\mathrm{Cov}(R_s,R_t).
\]
Since $f$ is the spectral density of the rewards,
$\mathrm{Cov}(R_s,R_t)=\frac1{2\pi}\int_{-\pi}^{\pi}
e^{i(t-s)\omega}f(\omega)\,d\omega$, so
\[
\begin{aligned}
\sum_{s,t=1}^ne^{-i(t-s)\omega_0}\,\mathrm{Cov}(R_s,R_t)
&=\frac1{2\pi}\int_{-\pi}^{\pi}\sum_{s,t=1}^n
e^{i(t-s)(\omega-\omega_0)}f(\omega)\,d\omega\\
&=\frac1{2\pi}\int_{-\pi}^{\pi}
\Big|\sum_{t=1}^ne^{it(\omega-\omega_0)}\Big|^2f(\omega)\,d\omega .
\end{aligned}
\]
Dividing by $n$,
\[
\inf_tc_t\le\frac1{2\pi}\int_{-\pi}^{\pi}
F_n(\omega-\omega_0)\,f(\omega)\,d\omega,
\]
where $F_n(x)=\frac1n\big|\sum_{t=1}^ne^{itx}\big|^2$ is the Fej\'er
kernel. By the Fej\'er--Lebesgue theorem \citep{katznelson2004}, the
right-hand side converges to $f(\omega_0)$ as $n\to\infty$ for almost
every $\omega_0$.

Hence $\inf_tc_t\le f(\omega_0)$ for almost every $\omega_0$, that is,
$\inf_tc_t\le\operatorname{ess\,inf}_\omega f(\omega)$.
\end{proof}

\subsection{Proof of Theorem~\ref{thm:spectral}}

We include a proof for completeness.

\begin{proof}
We show that every $c$ in
$[0,\operatorname{ess\,inf}_\omega f(\omega)]$ is the noise variance of
an independent-noise decomposition, that no independent-noise
decomposition has a larger noise variance, and that the
independent-noise decomposition with noise variance $c$ is unique in
distribution.

Let $0\le c\le\operatorname{ess\,inf}_\omega f(\omega)$. Since $f$ is the
spectral density of the rewards,
$\mathrm{Cov}(R_s,R_t)=\frac1{2\pi}\int_{-\pi}^{\pi}
e^{i(t-s)\omega}f(\omega)\,d\omega$, and
$\frac1{2\pi}\int_{-\pi}^{\pi}e^{i(t-s)\omega}\,d\omega=\mathbf 1\{s=t\}$.
Hence, for $n\in\mathbb N$ and real numbers $a_1,\dots,a_n$,
\[
\begin{aligned}
\sum_{s,t=1}^na_sa_t\big(\mathrm{Cov}(R_s,R_t)-c\,\mathbf 1\{s=t\}\big)
&=\frac1{2\pi}\int_{-\pi}^{\pi}\sum_{s,t=1}^na_sa_t\,
e^{i(t-s)\omega}\big(f(\omega)-c\big)\,d\omega\\
&=\frac1{2\pi}\int_{-\pi}^{\pi}
\Big|\sum_{t=1}^na_te^{it\omega}\Big|^2\big(f(\omega)-c\big)\,d\omega
\ge0,
\end{aligned}
\]
because $f(\omega)\ge c$ for almost every $\omega$. Hence the function
$(s,t)\mapsto\mathrm{Cov}(R_s,R_t)-c\,\mathbf 1\{s=t\}$ is symmetric and
positive semidefinite, so there is a Gaussian process $(\theta_t)$ with
$\mathbb E[\theta_t]=\mathbb E[R_t]$ and
$\mathrm{Cov}(\theta_s,\theta_t)=\mathrm{Cov}(R_s,R_t)-c\,\mathbf 1\{s=t\}$.
Let $(\varepsilon_t)$ be i.i.d.\ $\mathcal N(0,c)$ and independent of
$(\theta_t)$. Then $(\theta_t+\varepsilon_t)$ is a Gaussian process with
the same mean as the rewards and
\[
\mathrm{Cov}(\theta_s+\varepsilon_s,\ \theta_t+\varepsilon_t)
=\mathrm{Cov}(\theta_s,\theta_t)+c\,\mathbf 1\{s=t\}
=\mathrm{Cov}(R_s,R_t),
\]
so it has the distribution of the rewards. Since countable real sequence
spaces are standard Borel spaces, a regular conditional distribution
given $(\theta_t+\varepsilon_t)$ enables us to enlarge the original
reward probability space and realize $R_t=\theta_t+\varepsilon_t$ while
preserving the constructed joint distribution. Thus $(\theta_t)$, $(\varepsilon_t)$ is an
independent-noise decomposition with $\mathrm{Var}(\varepsilon_1)=c$.
The same argument applies to the other constructions in distribution
below.

We next show that no independent-noise decomposition has a larger noise
variance. By Definition~\ref{def:latent}, every independent-noise
decomposition is a latent decomposition. Since its noise is independent
of the latent mean and i.i.d.\ over time, its noise variance is
$c_t=\mathbb E[\mathrm{Var}(\varepsilon_t\mid\theta_t)]
=\mathrm{Var}(\varepsilon_1)$ for every $t$. Hence, by
Lemma~\ref{prop:bound}, no independent-noise decomposition has
$\mathrm{Var}(\varepsilon_1)>\operatorname{ess\,inf}_\omega f(\omega)$.

Finally, we show uniqueness. Definition~\ref{def:latent} does not
require the latent mean or the noise to be Gaussian, so we first show
that they are. Consider any independent-noise
decomposition $(\theta_t)$, $(\varepsilon_t)$ with
$\mathrm{Var}(\varepsilon_1)=c$. For
$n\in\mathbb N$ and $a_1,\dots,a_n\in\mathbb R$, the variable
$\sum_{t=1}^na_t(\theta_t+\varepsilon_t)$ is Gaussian and is the sum
of the independent variables $\sum_{t=1}^na_t\theta_t$ and
$\sum_{t=1}^na_t\varepsilon_t$. By Cram\'er's decomposition theorem
\citep{cramer1936}, both are Gaussian. Hence $(\theta_t)$ and
$(\varepsilon_t)$ are Gaussian processes.

The $\varepsilon_t$ are
independent with mean zero and variance $c$, so they are i.i.d.\
$\mathcal N(0,c)$. Since $(\theta_t)$ and $(\varepsilon_t)$ are
independent, $(\theta_t)$ has the same mean as the rewards and
\begin{equation}\label{eq:latent-cov}
\mathrm{Cov}(\theta_s,\theta_t)=\mathrm{Cov}(R_s,R_t)-c\,\mathbf 1\{s=t\},
\end{equation}
that is, spectral density $f-c$. A Gaussian process is determined by its
mean and covariances, so the distribution of
$((\theta_t),(\varepsilon_t))$ is determined by $c$.
\end{proof}

\subsection{Proof of Corollary~\ref{cor:ar1} and the claims in Example~\ref{ex:ar1}}

\begin{proof}[Proof of Corollary~\ref{cor:ar1}]
Let $\sigma_\theta^2=\frac{\sigma_\eta^2}{1-\gamma^2}$. The latent
mean is a stationary AR(1) process with variance $\sigma_\theta^2$, so
$\mathrm{Cov}(\theta_t,\theta_{t+j})=\sigma_\theta^2\gamma^{|j|}$. The
noise is i.i.d.\ with variance $\sigma_\varepsilon^2$ and independent of
the latent mean, so, for all $t$ and $j$,
\begin{equation}\label{eq:ar1-cov}
\mathrm{Cov}(R_t,R_{t+j})
=\mathrm{Cov}(\theta_t,\theta_{t+j})
+\mathrm{Cov}(\varepsilon_t,\varepsilon_{t+j})
=\sigma_\theta^2\gamma^{|j|}+\sigma_\varepsilon^2\,\mathbf 1\{j=0\}.
\end{equation}
These covariances are absolutely summable, so the spectral density is
$f(\omega)=\sum_{j=-\infty}^{\infty}\mathrm{Cov}(R_t,R_{t+j})\,
e^{-ij\omega}$. Summing two geometric series gives
\begin{equation}\label{eq:geom-series}
\begin{aligned}
\sum_{j=-\infty}^{\infty}\gamma^{|j|}e^{-ij\omega}
&=1+\sum_{j=1}^{\infty}\big(\gamma e^{-i\omega}\big)^j
+\sum_{j=1}^{\infty}\big(\gamma e^{i\omega}\big)^j\\
&=1+\frac{\gamma e^{-i\omega}}{1-\gamma e^{-i\omega}}
+\frac{\gamma e^{i\omega}}{1-\gamma e^{i\omega}}
=\frac{1-\gamma^2}{1-2\gamma\cos\omega+\gamma^2}.
\end{aligned}
\end{equation}
Substituting \eqref{eq:ar1-cov} and using
$\sigma_\theta^2(1-\gamma^2)=\sigma_\eta^2$, we obtain
\[
\begin{aligned}
f(\omega)
&=\sum_{j=-\infty}^{\infty}\mathrm{Cov}(R_t,R_{t+j})\,e^{-ij\omega}
=\sum_{j=-\infty}^{\infty}\big(\sigma_\theta^2\gamma^{|j|}
+\sigma_\varepsilon^2\,\mathbf 1\{j=0\}\big)e^{-ij\omega}\\
&=\sigma_\varepsilon^2
+\frac{\sigma_\theta^2(1-\gamma^2)}{1-2\gamma\cos\omega+\gamma^2}
=\sigma_\varepsilon^2
+\frac{\sigma_\eta^2}{1-2\gamma\cos\omega+\gamma^2}.
\end{aligned}
\]
Since $\gamma\ge0$, the denominator $1-2\gamma\cos\omega+\gamma^2$ is
largest at $\omega=\pi$, where it equals $(1+\gamma)^2$. Since $f$ is
continuous,
\[
\operatorname*{ess\,inf}_\omega f(\omega)
=\sigma_\varepsilon^2+\frac{\sigma_\eta^2}{(1+\gamma)^2}.
\]
Theorem~\ref{thm:spectral} now gives the interval. If
$\sigma_\varepsilon^2>0$ and $\sigma_\eta^2>0$, then
\[
0<\sigma_\varepsilon^2
<\sigma_\varepsilon^2+\frac{\sigma_\eta^2}{(1+\gamma)^2},
\]
so $\sigma_\varepsilon^2$ lies in the interior of the interval.
\end{proof}

\begin{proof}[Proof of the claims in Example~\ref{ex:ar1}]
Let $\gamma>0$ and $\sigma_\eta^2>0$, and let $c$ be a noise variance in
the interval of Corollary~\ref{cor:ar1}. We show that the latent mean of
the independent-noise decomposition with noise variance $c$ satisfies
the recursion in Example~\ref{ex:ar1}, and we compute $\phi$.

Let $(\theta'_t)$, $(\varepsilon'_t)$ be this decomposition. Its latent
mean $(\theta'_t)$ is a Gaussian process with mean
$\mu=\mathbb E[R_t]$. By \eqref{eq:latent-cov} and \eqref{eq:ar1-cov},
\[
\begin{aligned}
\mathrm{Cov}(\theta'_t,\theta'_{t+j})
&=\mathrm{Cov}(R_t,R_{t+j})-c\,\mathbf 1\{j=0\}\\
&=\sigma_\theta^2\gamma^{|j|}+(\sigma_\varepsilon^2-c)\,\mathbf 1\{j=0\},
\end{aligned}
\]
where $\sigma_\theta^2=\frac{\sigma_\eta^2}{1-\gamma^2}$. We write
$\lambda(j)$ for the right-hand side.

To see that $(\theta'_t)$ satisfies the recursion, let
$\psi_t=(\theta'_t-\mu)-\gamma(\theta'_{t-1}-\mu)$. For $k\ge0$,
\[
\begin{aligned}
\mathrm{Cov}(\psi_t,\psi_{t+k})
&=\mathrm{Cov}\big(\theta'_t-\gamma\theta'_{t-1},\
\theta'_{t+k}-\gamma\theta'_{t+k-1}\big)\\
&=\lambda(k)-\gamma\,\lambda(k-1)-\gamma\,\lambda(k+1)+\gamma^2\lambda(k)\\
&=(1+\gamma^2)\,\lambda(k)-\gamma\,\lambda(k-1)-\gamma\,\lambda(k+1).
\end{aligned}
\]
For $k\ge2$, the indicator terms vanish and the terms with
$\sigma_\theta^2$ give
$\sigma_\theta^2\big((1+\gamma^2)\gamma^k-\gamma^k-\gamma^{k+2}\big)=0$,
so $\mathrm{Cov}(\psi_t,\psi_{t+k})=0$. For $k=1$, the terms with
$\sigma_\theta^2$ cancel in the same way, and the indicator term of
$\lambda(0)$ gives
$\mathrm{Cov}(\psi_t,\psi_{t+1})=-\gamma\,(\sigma_\varepsilon^2-c)$.

If $c=\sigma_\varepsilon^2$, the $\psi_t$ are uncorrelated and jointly
Gaussian, hence i.i.d., and we set $\zeta_t=\psi_t$ and $\phi=0$.

If $c\ne\sigma_\varepsilon^2$, then
$\mathrm{Cov}(\psi_t,\psi_{t+1})\ne0$, so $(\psi_t)$ is a stationary
Gaussian process whose covariances vanish beyond lag one but not at lag
one. Hence it is a moving average of order one
\citep{brockwell1991}:
$\psi_{t+1}=\zeta_{t+1}+\phi\,\zeta_t$ for an uncorrelated sequence
$(\zeta_t)$ and some $\phi\in[-1,1]$ with $\phi\ne0$. The $\zeta_t$ are
jointly Gaussian and hence i.i.d.

In both cases, $\psi_{t+1}=\zeta_{t+1}+\phi\,\zeta_t$ for i.i.d.\
Gaussian $\zeta_t$. By the definition of $\psi_{t+1}$, this is
\[
\theta'_{t+1}-\mu=\gamma\,(\theta'_t-\mu)+\zeta_{t+1}+\phi\,\zeta_t,
\]
the recursion in Example~\ref{ex:ar1}.

It remains to compute $\phi$. Since $\lambda(-1)=\lambda(1)$ and
$\sigma_\theta^2(1-\gamma^2)=\sigma_\eta^2$,
\[
\begin{aligned}
\mathrm{Var}(\psi_t)
&=(1+\gamma^2)\,\lambda(0)-2\gamma\,\lambda(1)\\
&=(1+\gamma^2)(\sigma_\theta^2+\sigma_\varepsilon^2-c)
-2\gamma^2\sigma_\theta^2
=\sigma_\eta^2+(1+\gamma^2)(\sigma_\varepsilon^2-c).
\end{aligned}
\]
Since the $\zeta_t$ are i.i.d.,
$\mathrm{Var}(\psi_t)=\mathrm{Var}(\zeta_1)(1+\phi^2)$ and
$\mathrm{Cov}(\psi_t,\psi_{t+1})=\phi\,\mathrm{Var}(\zeta_1)$. Since
$\mathrm{Var}(\psi_t)>0$, dividing the second equation by the first
and using
$\mathrm{Cov}(\psi_t,\psi_{t+1})=-\gamma\,(\sigma_\varepsilon^2-c)$
gives
\[
\frac{\phi}{1+\phi^2}
=\frac{-\gamma\,(\sigma_\varepsilon^2-c)}
{\sigma_\eta^2+(1+\gamma^2)(\sigma_\varepsilon^2-c)}.
\]
For $\gamma=0.5$, $\sigma_\eta^2=0.75$ and $\sigma_\varepsilon^2=1$, the
right-hand side equals $-\frac14$, $-\frac2{11}$, $0$ and $\frac12$ for
$c=0$, $0.5$, $1$ and $\frac43$. The solutions in $[-1,1]$ are
$\phi=-2+\sqrt3\approx-0.27$,
$\phi=\frac{-11+\sqrt{105}}4\approx-0.19$, $\phi=0$ and $\phi=1$.
\end{proof}

\subsection{Proof of Proposition~\ref{prop:bern-general}}

\begin{proof}
We first record a fact. Suppose that,
conditionally on $(\theta'_t)$, the rewards
$R_t=\theta'_t+\varepsilon'_t$ are independent with
$R_t\sim\mathrm{Bernoulli}(\theta'_t)$. Then $(\theta'_t)$,
$(\varepsilon'_t)$ satisfies Definition~\ref{def:latent}. Indeed, the conditional
distribution of $\varepsilon'_t$ given $(\theta'_s)$ is that of
$\mathrm{Bernoulli}(\theta'_t)-\theta'_t$, which depends only on
$\theta'_t$, in the same way for every $t$, and has mean zero.
For the conditional independence in Definition~\ref{def:latent}, let $f$ and $g$ be bounded measurable
functions, with $g$ a function of $(\theta'_s,\varepsilon'_s)_{s\ne t}$.
Conditionally on $(\theta'_s)$, $\varepsilon'_t$ is independent of
$(\varepsilon'_s)_{s\ne t}$, and
$\mathbb E[f(\varepsilon'_t)\mid(\theta'_s)]
=\mathbb E[f(\varepsilon'_t)\mid\theta'_t]$, so
\[
\begin{aligned}
\mathbb E[f(\varepsilon'_t)\,g\mid\theta'_t]
&=\mathbb E\big[\mathbb E[f(\varepsilon'_t)\mid\theta'_t]\,
\mathbb E[g\mid(\theta'_s)]\ \big|\ \theta'_t\big]\\
&=\mathbb E[f(\varepsilon'_t)\mid\theta'_t]\;\mathbb E[g\mid\theta'_t].
\end{aligned}
\]

Let $C$ be the set of $c$ such that the bandit has a latent
decomposition with noise variance $c_t=c$ for all $t$, and let
$c^\ast=\sup C$. The decomposition $\theta_t=R_t$, $\varepsilon_t=0$ has
noise variance $0$, so $0\in C$. By Lemma~\ref{prop:bound}, every $c\in C$
satisfies $c\le\operatorname{ess\,inf}_\omega f(\omega)$, so
$c^\ast\le\operatorname{ess\,inf}_\omega f(\omega)$. It remains to show
that every $c'\in[0,c^\ast)$ lies in $C$.

Fix such a $c'$. By the definition of $c^\ast$, there is $c\in C$ with
$c>c'$. Let $(\theta_t)$, $(\varepsilon_t)$ be a latent decomposition
with noise variance $c$ at every $t$. We first record three properties of
this decomposition. By the conditional independence in
Definition~\ref{def:latent}, conditionally on $(\theta_s)$ the variables
$\varepsilon_t$, and hence the rewards $R_t=\theta_t+\varepsilon_t$, are
independent, and the conditional distribution of $R_t$ depends on
$(\theta_s)$ only through $\theta_t$. By the mean-zero condition,
$\mathbb E[R_t\mid\theta_t]=\theta_t$. Since $R_t\in\{0,1\}$, each
$\theta_t$ lies in $[0,1]$ and $R_t\sim\mathrm{Bernoulli}(\theta_t)$
conditionally on $(\theta_s)$. In particular,
$\mathbb E[\theta_t(1-\theta_t)]
=\mathbb E[\mathrm{Var}(\varepsilon_t\mid\theta_t)]=c$.

Let $\alpha=1-\frac{c'}{c}\in(0,1]$, let $(U_t)$ be i.i.d.\
$\mathrm{Bernoulli}(\alpha)$, independent of $(\theta_t)$ and $(R_t)$,
and set
\[
\theta'_t=U_tR_t+(1-U_t)\,\theta_t .
\]
We show that $(\theta'_t)$ is a spread of $(\theta_t)$,
$(\varepsilon_t)$. Conditionally on $(\theta_s)$, the pairs $(U_t,R_t)$
are independent across $t$, and $\theta'_t$ is a function of $U_t$, $R_t$
and $\theta_t$, so the pairs $(\theta'_t,R_t)$ are independent across
$t$, with a distribution that depends on $(\theta_s)$ only through
$\theta_t$. Moreover,
\[
\mathbb E[\theta'_t\mid\theta_t]
=\alpha\,\mathbb E[R_t\mid\theta_t]+(1-\alpha)\,\theta_t
=\theta_t .
\]
If $U_t=1$, then $R_t=\theta'_t$. If $U_t=0$, then $\theta'_t=\theta_t$
and $R_t\sim\mathrm{Bernoulli}(\theta_t)$. In both cases
$\mathbb P\big(R_t=1\mid(\theta_s),U_t,\theta'_t\big)=\theta'_t$, and
hence $\mathbb P\big(R_t=1\mid(\theta_s),\theta'_t\big)=\theta'_t$.

The perturbation of this spread is
$\zeta_t=\theta'_t-\theta_t=U_t(R_t-\theta_t)$. Since $U_t$ is
independent of $(\theta_t)$ and $(R_t)$, with $U_t^2=U_t$ and
$\mathbb E[U_t]=\alpha$, and since
$\mathbb E[R_t-\theta_t\mid\theta_t]=0$,
\[
\mathrm{Var}(\zeta_t\mid\theta_t)
=\mathbb E\big[U_t\,(R_t-\theta_t)^2\mid\theta_t\big]
=\alpha\,\mathrm{Var}(R_t\mid\theta_t)
=\alpha\,\theta_t(1-\theta_t).
\]
Taking expectations,
$\mathbb E[\mathrm{Var}(\zeta_t\mid\theta_t)]
=\alpha\,\mathbb E[\theta_t(1-\theta_t)]=\alpha c$.
By Lemma~\ref{lem:spread}, $(\theta'_t)$, with noise
$\varepsilon'_t=R_t-\theta'_t$, is a latent decomposition of the same
bandit with noise variance $c-\alpha c=c'$ at every $t$. Hence $c'\in C$.

Hence $[0,c^\ast)\subseteq C\subseteq[0,c^\ast]$, so $C$ is an
interval with endpoints $0$ and $c^\ast$.

Suppose now that $c^\ast>0$, and let $c\in C$ with $c>0$, with a
latent decomposition $(\theta_t)$, $(\varepsilon_t)$ of noise variance
$c$ at every $t$. The argument above uses only that the $U_t$ are
independent of each other and of $(\theta_t)$ and $(R_t)$, not that they
are identically distributed. Taking instead the deterministic
$U_t=\mathbf 1\{t\text{ even}\}$ gives a spread with perturbation
$\zeta_t=U_t(R_t-\theta_t)$, so
$\mathbb E[\mathrm{Var}(\zeta_t\mid\theta_t)]
=U_t\,\mathbb E[\theta_t(1-\theta_t)]=U_t\,c$. By
Lemma~\ref{lem:spread}, it is a latent decomposition whose noise variance
is $(1-U_t)\,c$, which equals $0$ at even $t$ and $c$ at odd $t$.
\end{proof}

\subsection{Proof of the claims in Example~\ref{ex:switch}}\label{app:ex-switch}

We prove the claims about smooth switching: it is a latent decomposition
of the same rewards, its noise variance is $0.19$, and $0.19$ is the
minimum of the spectral density of the rewards. The noise variances of
regime switching and of the decomposition without noise are immediate,
since $\theta_t(1-\theta_t)=0.16$ when $\theta_t\in\{0.2,0.8\}$ and
$\theta_t(1-\theta_t)=0$ when $\theta_t=R_t$. For volatility clustering
and long memory, Proposition~\ref{prop:invisible} shows that they are
latent decompositions of the same rewards,
Appendix~\ref{app:cond-noise} shows that their noise variance is $0.12$,
and Appendix~\ref{app:lm-not-hmm} proves the claims about the lengths of
volatile spells under long memory and shows that its latent mean is not
the output of a finite-state hidden Markov model. These two
decompositions have the same distribution of $\theta_t$ at each $t$:
under both, $\theta_t$ is drawn from the same distribution given the
state $s_t$ and whether period $t$ is volatile, and period $t$ is
volatile with probability $\frac12$, independently of the state.

\begin{proof}
Let $(w_k)_{k\ge1}$ be a Markov chain on $\{-1,1\}$ that starts uniformly
at random and moves from $v$ to $v'$ with probability
$\frac12\big(1+\frac{1}{\sqrt2}vv'\big)$. To move from $v$ to $v'$ in two
steps, the chain moves from $v$ to some $y\in\{-1,1\}$ and then from $y$
to $v'$. Hence it moves from $v$ to $v'$ in two steps with probability
\[
\sum_{y\in\{-1,1\}}\frac12\Big(1+\frac{1}{\sqrt2}vy\Big)\cdot
\frac12\Big(1+\frac{1}{\sqrt2}yv'\Big)
=\frac14\sum_{y\in\{-1,1\}}\Big(1+\frac{1}{\sqrt2}(v+v')\,y
+\frac12vv'y^2\Big)
=\frac12\Big(1+\frac12vv'\Big),
\]
where the last equality holds because $y^2=1$ and the two values of $y$
sum to zero.

Let $e_t=w_{2t-1}$, $u_t=w_{2t}$ and $s_t=\frac12+\frac{3}{10}u_t$. Each
of $(e_t)$ and $(u_t)$ consists of every second term of $(w_k)$, so it is
a Markov chain that moves from $v$ to $v'$ with probability
$\frac12\big(1+\frac12vv'\big)$. It starts uniformly at random:
$e_1=w_1$ is uniform by construction, and $u_1=w_2$ is uniform because
\[
\mathbb P(w_2=y)
=\sum_{v\in\{-1,1\}}\frac12\cdot\frac12\Big(1+\frac{1}{\sqrt2}vy\Big)
=\frac12 .
\]
The probability $\frac12\big(1+\frac12vv'\big)$ equals $\frac34$ when
$v'=v$ and $\frac14$ when $v'\ne v$, so, each period, with probability
$\frac12$, the chain is redrawn uniformly at random. The signs of smooth
switching and the state of the arm evolve in the same way, so $(e_t)$ has
the distribution of the signs of smooth switching, and $(s_t)$ has the
distribution of the state of the arm.

Conditionally on $(w_k)$, let the rewards be independent with
$R_t\sim\mathrm{Bernoulli}(s_t)$. Since $(s_t)$ has the distribution of
the state of the arm, $(R_t)$ has the distribution of the rewards of the
arm. It remains to show that, conditionally on $(e_s)$, the rewards are
independent with $\mathbb P\big(R_t=1\mid(e_s)\big)=\theta_t$, where
$\theta_t=\frac12+\frac{\sqrt2}{10}(e_t+e_{t+1})$ is the success
probability of smooth switching. This conditional distribution depends on
$(e_s)$ only through $(\theta_s)$. By the fact recorded at the start of
the proof of Proposition~\ref{prop:bern-general}, $(\theta_t)$, with
$\varepsilon_t=R_t-\theta_t$, is then a latent decomposition of these
rewards.

We first show that, conditionally on $(e_s)$, the rewards are
independent. By the Markov property of $(w_k)$, conditionally on its odd
terms $(e_s)$, its even terms $u_t$ are independent. Each $R_t$ depends
on $(w_k)$ only through $u_t$, so, conditionally on $(e_s)$, the pairs
$(u_t,R_t)$, and hence the rewards, are independent across $t$.

We next show that $\mathbb P\big(R_t=1\mid(e_s)\big)=\theta_t$. By the
Markov property, conditionally on $(e_s)$, the probability that $u_t=y$
is the probability of moving from $e_t$ to $y$ and then to $e_{t+1}$,
divided by the two-step probability in the first display:
\[
\mathbb P\big(u_t=y\mid(e_s)\big)
=\frac{\big(1+\frac{1}{\sqrt2}\,e_ty\big)
\big(1+\frac{1}{\sqrt2}\,e_{t+1}y\big)}
{2\big(1+\frac12\,e_te_{t+1}\big)} .
\]
Taking the difference between $y=1$ and $y=-1$,
\[
\mathbb E\big[u_t\mid(e_s)\big]
=\frac{\frac{1}{\sqrt2}\,(e_t+e_{t+1})}{1+\frac12\,e_te_{t+1}}
=\frac{\sqrt2}{3}\,(e_t+e_{t+1}),
\]
where the second equality holds because $e_t+e_{t+1}=0$ when
$e_te_{t+1}=-1$. Since
$\mathbb P\big(R_t=1\mid(w_k)\big)=s_t=\frac12+\frac{3}{10}u_t$,
\[
\mathbb P\big(R_t=1\mid(e_s)\big)
=\frac12+\frac{3}{10}\,\mathbb E\big[u_t\mid(e_s)\big]
=\frac12+\frac{\sqrt2}{10}\,(e_t+e_{t+1})
=\theta_t .
\]

The noise variance of smooth switching is
\[
\begin{aligned}
\mathbb E[\theta_t(1-\theta_t)]
&=\frac14-\frac{2}{100}\,\mathbb E\big[(e_t+e_{t+1})^2\big]\\
&=\frac14-\frac{2}{100}\cdot3\\
&=0.19 .
\end{aligned}
\]

Finally, we show that $0.19$ is the minimum of the spectral density of
the rewards. The chain $(u_t)$ keeps its value with probability $\frac34$
and changes sign with probability $\frac14$, so
$\mathbb E[u_{t+1}\mid u_t]=\frac34u_t-\frac14u_t=\frac12u_t$, and
iterating gives $\mathbb E[u_{t+k}\mid u_t]=2^{-k}u_t$. Since
$\mathbb E[u_t]=0$ and $u_t^2=1$, we have
$\mathrm{Cov}(u_t,u_{t+k})
=\mathbb E\big[u_t\,\mathbb E[u_{t+k}\mid u_t]\big]=2^{-k}$, so
$\mathrm{Cov}(s_t,s_{t+k})=0.09\cdot2^{-k}$. Regime switching is a latent
decomposition with latent mean $s_t$ and noise variance $0.16$, so, by
\eqref{eq:lemma-cov},
\[
\mathrm{Cov}(R_t,R_{t+j})=0.09\cdot2^{-|j|}+0.16\cdot\mathbf 1\{j=0\}.
\]
These covariances are absolutely summable, so the spectral density is
$f(\omega)=\sum_{j=-\infty}^{\infty}\mathrm{Cov}(R_t,R_{t+j})\,
e^{-ij\omega}$. By \eqref{eq:geom-series} with $\gamma=\frac12$,
\[
f(\omega)
=0.16+0.09\sum_{j=-\infty}^{\infty}2^{-|j|}e^{-ij\omega}
=0.16+\frac{0.09\,\big(1-\frac14\big)}{1-\cos\omega+\frac14}
=0.16+\frac{0.0675}{1.25-\cos\omega},
\]
which is smallest at $\omega=\pi$, where it equals
$0.16+\frac{0.0675}{2.25}=0.19$. By Lemma~\ref{prop:bound}, no latent
decomposition of these rewards has a constant noise variance above $0.19$,
so smooth switching attains the largest one.
\end{proof}

\subsection{The long-memory latent mean is not a finite-state hidden
Markov model}\label{app:lm-not-hmm}

We prove the claims about long memory made after
Example~\ref{ex:switch}: the probability that $k$ consecutive periods are
all volatile decays like $k^{-1/2}$, and the latent mean is not the
output of a finite-state hidden Markov model. A finite-state hidden
Markov model consists of a time-homogeneous Markov chain on a finite set,
the hidden state, and outputs that, conditionally on the hidden states,
are independent, each with a distribution that depends only on the
current hidden state. For the output of such a model, the probability
that $k$ consecutive periods are all volatile either does not tend to
zero or has a geometric upper bound, and under long memory it does
neither.

\begin{proof}
Let $V_t$ indicate that $\theta_t\notin\{0.2,0.8\}$, that is, that
period $t$ is volatile, and let
\[
p_k=\mathbb P(V_1=\cdots=V_k=1).
\]

Under long memory, $\mathbb P(V_1=1)=\frac12$. By stationarity, the
observation time need not be the start of a spell. The full calm and
volatile spells have the same distribution, so an alternating cycle
has expected length $2\mathbb E[D]$. In a volatile spell of length $D$,
there are $\max\{D-k+1,0\}$ starting positions with at least $k$ consecutive
volatile periods. By the stationary renewal-reward formula,
\[
\begin{aligned}
p_k&=\frac{\mathbb E[\max\{D-k+1,0\}]}{2\,\mathbb E[D]}\\
&=\frac{1}{2\,\mathbb E[D]}\sum_{m\ge k}\mathbb P(D\ge m)\\
&=\frac{1}{2\,\mathbb E[D]}\sum_{m\ge k}m^{-3/2}.
\end{aligned}
\]
This tends to $0$, because the series $\sum_{m\ge1}m^{-3/2}$ converges,
and since
\[
\sum_{m\ge k}m^{-3/2}
\ge\int_k^\infty x^{-3/2}\,dx
=2k^{-1/2},
\]
we have $p_k\ge k^{-1/2}/\mathbb E[D]$, so $p_k$ does not decay
geometrically. Suppose that $\theta_t=g(Z_t)$ for a stationary Markov
chain $(Z_t)$ on a finite set, and let $A$ be the set of states $z$ with
$g(z)\notin\{0.2,0.8\}$. Then
$p_k=\mathbb P(Z_1\in A,\dots,Z_k\in A)$, which contradicts
Lemma~\ref{lem:run-prob}. Hence $\theta_t$ is not a function of any
finite-state stationary Markov chain.

Finally, suppose that $(\theta_t)$ is the output of a time-homogeneous
hidden Markov model with a finite hidden state. Because $\theta_t$
takes finitely many values, we may include it in the hidden state, so
$\theta_t$ is a function of a time-homogeneous Markov chain on a finite
set. Since $(\theta_t)$ is stationary, starting this chain from a limit
point of the Ces\`aro averages of its marginal distributions makes the
chain stationary and preserves the distribution of $(\theta_t)$, which
contradicts the conclusion above.
\end{proof}

\begin{lemma}\label{lem:run-prob}
Let $(Z_t)$ be a stationary Markov chain on a finite set, let $A$ be a
set of its states, and let
$p_k=\mathbb P(Z_1\in A,\dots,Z_k\in A)$. Then $p_k$ either has a
geometric upper bound or does not tend to $0$.
\end{lemma}

\begin{proof}
Let $P$ be the transition matrix and $\pi$ the stationary distribution
of $(Z_t)$; restricting the set, we may assume that $\pi_z>0$ for every
state $z$. Let $Q$ be the restriction of $P$ to $A$. Then
\[
p_k=\sum_{z\in A}\pi_z\big(Q^{k-1}\mathbf 1\big)_z .
\]
If the spectral radius of $Q$ is less than $1$, then
$p_k\le C\rho^k$ for some $C<\infty$ and $\rho<1$.

Otherwise, since $Q$ is nonnegative, it has an eigenvector $x\ge0$,
$x\ne0$, with $Qx=x$. Let $B$ be the set of $z\in A$ with
$x_z=\max_{z'}x_{z'}$. For $z\in B$,
\[
x_z=\sum_{z'\in A}P_{zz'}x_{z'}
\le x_z\sum_{z'\in A}P_{zz'}\le x_z,
\]
so equality holds throughout: $P_{zz'}>0$ implies $z'\in B$. Hence
the chain never leaves $B$ once it enters, and
$p_k\ge\pi(B)>0$ for all $k$.
\end{proof}

\subsection{Proof of Theorem~\ref{thm:measures}}

\begin{proof}
By
Definition~\ref{def:latent}, conditionally on $\theta_t$, the noise
$\varepsilon_t$ has mean zero and is independent of
$(\theta_{t+1},\varepsilon_{t+1})$, and conditionally on $\theta_{t+1}$,
the noise $\varepsilon_{t+1}$ has mean zero and is independent of
$\theta_t$. Hence
\[
\mathbb E[\varepsilon_t\mid\theta_t,\theta_{t+1}]=0,
\quad
\mathbb E[\varepsilon_{t+1}\mid\theta_t,\theta_{t+1}]=0,
\quad
\mathbb E[\varepsilon_t\mid\theta_t,\theta_{t+1},\varepsilon_{t+1}]=0,
\]
and therefore, by the tower property,
\[
\mathbb E[(\theta_{t+1}-\theta_t)\,\varepsilon_t]
=\mathbb E[(\theta_{t+1}-\theta_t)\,\varepsilon_{t+1}]
=\mathbb E[\varepsilon_t\,\varepsilon_{t+1}]
=0 .
\]
Since $R_{t+1}-R_t=(\theta_{t+1}-\theta_t)+\varepsilon_{t+1}-\varepsilon_t$,
expanding the square and using these three identities and
\[
\mathbb E[\varepsilon_s^2]
=\mathbb E\big[\mathbb E[\varepsilon_s^2\mid\theta_s]\big]
=\mathbb E\big[\mathrm{Var}(\varepsilon_s\mid\theta_s)\big]
=c_s
\]
for $s=t,t+1$, where the second equality uses
$\mathbb E[\varepsilon_s\mid\theta_s]=0$, gives
\[
\begin{aligned}
\mathbb E\big[(R_{t+1}-R_t)^2\big]
&=\mathbb E\big[(\theta_{t+1}-\theta_t)^2\big]
+\mathbb E[\varepsilon_{t+1}^2]+\mathbb E[\varepsilon_t^2]\\
&=\mathbb E\big[(\theta_{t+1}-\theta_t)^2\big]+c_t+c_{t+1},
\end{aligned}
\]
which is the identity.

For part (a), suppose that the rewards are Gaussian, the decomposition
has independent noise, and $\mathbb E[R_{t+1}]=\mathbb E[R_t]$. Then
\[
R_{t+1}-R_t
=(\theta_{t+1}-\theta_t)+(\varepsilon_{t+1}-\varepsilon_t)
\]
is normal, and its two summands are independent, because the noise
process is independent of the latent mean process. By Cram\'er's
decomposition theorem \citep{cramer1936}, $\theta_{t+1}-\theta_t$ is
normal.

Since $\mathbb E[\varepsilon_t]=\mathbb E[\varepsilon_{t+1}]=0$, its
mean is
\[
\mathbb E[\theta_{t+1}]-\mathbb E[\theta_t]
=\mathbb E[R_{t+1}]-\mathbb E[R_t]=0,
\]
so its variance equals its second moment, which is $D_t$ by the
identity, where
$D_t=\mathbb E[(R_{t+1}-R_t)^2]-c_t-c_{t+1}$.

Hence $\theta_{t+1}-\theta_t$ is normal with mean zero and variance
$D_t$, and its mean absolute value is $\sqrt{2D_t/\pi}$; this also
holds when $D_t=0$.

If $D_t>0$, this normal variable has no atom at zero, so
$\mathbb P(\theta_{t+1}\ne\theta_t)=1$.

For Bernoulli rewards, $\theta_t$ and $\theta_{t+1}$ lie in $[0,1]$, so
$|\theta_{t+1}-\theta_t|\le1$ and hence
\[
\mathbb E[|\theta_{t+1}-\theta_t|]
\ge\mathbb E\big[(\theta_{t+1}-\theta_t)^2\big]
=D_t .
\]
By Jensen's inequality,
\[
\mathbb E[|\theta_{t+1}-\theta_t|]
\le\sqrt{\mathbb E\big[(\theta_{t+1}-\theta_t)^2\big]}
=\sqrt{D_t}.
\]

Moreover, since $\theta_t$ and $\theta_{t+1}$ lie in $[0,1]$,
\[
\mathbb P(\theta_{t+1}\ne\theta_t)
=\mathbb E\big[\mathbf 1\{\theta_{t+1}\ne\theta_t\}\big]
\ge\mathbb E\big[(\theta_{t+1}-\theta_t)^2\big]
=D_t .
\]

For the last statement of (b), let $(\theta_t)$, $(\varepsilon_t)$ be a latent
decomposition with $\theta_t\in(0,1)$ for all $t$ almost surely, and fix
$\delta>0$. Since $R_t\in\{0,1\}$ has conditional mean $\theta_t$ given
$\theta_t$, its noise variance at time $t$ is
\[
\mathbb E[\mathrm{Var}(\varepsilon_t\mid\theta_t)]
=\mathbb E[\mathrm{Var}(R_t\mid\theta_t)]
=\mathbb E[\theta_t(1-\theta_t)].
\]
Let $\kappa=\min\{1,\sqrt{12\delta}\}$, and let $(\theta'_t)$ be the spread
(Definition~\ref{def:spread}) of $(\theta_t)$, $(\varepsilon_t)$ whose kernel $\mu_x$ is the distribution
of
\[
x+\kappa\min\{x,1-x\}\,U,
\]
where $U$ is uniform on $[-1,1]$. This distribution lies on $[0,1]$, since
$\kappa\min\{x,1-x\}\le\min\{x,1-x\}$, and has mean $x$. By
Lemma~\ref{lem:spread}, $(\theta'_t)$ is a latent decomposition of the same
bandit, and its noise variance at time $t$ is
\[
\begin{aligned}
&\mathbb E[\theta_t(1-\theta_t)]
-\mathbb E\big[\kappa^2\min\{\theta_t,1-\theta_t\}^2\big]\,
\mathbb E[U^2]\\
&=\mathbb E[\theta_t(1-\theta_t)]
-\frac{\kappa^2}{3}\,
\mathbb E\big[\min\{\theta_t,1-\theta_t\}^2\big].
\end{aligned}
\]
Since $\min\{\theta_t,1-\theta_t\}\le\frac12$, the two noise
variances differ by at most $\frac{\kappa^2}{12}\le\delta$.

Moreover, by Definition~\ref{def:spread}, conditionally on $(\theta_s)$,
$\theta'_t$ and $\theta'_{t+1}$ are independent, and $\theta'_{t+1}$ has
distribution $\mu_{\theta_{t+1}}$, which has no atoms, since
$\kappa\min\{\theta_{t+1},1-\theta_{t+1}\}>0$ almost surely. Hence
\[
\mathbb P\big(\theta'_{t+1}=\theta'_t\mid(\theta_s)\big)=0,
\]
and so $\mathbb P(\theta'_{t+1}\ne\theta'_t)=1$.
\end{proof}

\subsection{Proof of Theorem~\ref{thm:posterior}(a)}

\begin{proof}
The policy selects each action as a function of the history and of
randomization independent of $(\theta_{s,b})$ and $(\varepsilon_{s,b})$,
so $H_t$ is a function of this randomization and of
$(\theta_{s,b},\varepsilon_{s,b})_{s<t}$. By
Definition~\ref{def:latent}, conditionally on $\theta_{t,a}$, the noise
$\varepsilon_{t,a}$ is therefore independent of $H_t$, so
\[
\mathbb E[\varepsilon_{t,a}\mid\theta_{t,a},H_t]=0,
\qquad
\mathbb E[\varepsilon_{t,a}^2\mid\theta_{t,a},H_t]
=\mathrm{Var}(\varepsilon_{t,a}\mid\theta_{t,a}).
\]

Hence, by the tower property,
\[
\begin{aligned}
\mathbb E[R_{t,a}\mid H_t]
&=\mathbb E[\theta_{t,a}\mid H_t]
+\mathbb E\big[\mathbb E[\varepsilon_{t,a}\mid\theta_{t,a},H_t]
\,\big|\,H_t\big]\\
&=\mathbb E[\theta_{t,a}\mid H_t].
\end{aligned}
\]

Moreover,
\[
\begin{aligned}
\mathrm{Var}(R_{t,a}\mid H_t)
&=\mathbb E\big[(R_{t,a}-\mathbb E[R_{t,a}\mid H_t])^2\,\big|\,H_t\big]\\
&=\mathbb E\big[(\theta_{t,a}-\mathbb E[\theta_{t,a}\mid H_t]
+\varepsilon_{t,a})^2\,\big|\,H_t\big]\\
&=\mathbb E\big[(\theta_{t,a}-\mathbb E[\theta_{t,a}\mid H_t])^2
\,\big|\,H_t\big]
+2\,\mathbb E\big[(\theta_{t,a}-\mathbb E[\theta_{t,a}\mid H_t])\,
\varepsilon_{t,a}\,\big|\,H_t\big]
+\mathbb E[\varepsilon_{t,a}^2\mid H_t]\\
&=\mathrm{Var}(\theta_{t,a}\mid H_t)
+2\,\mathbb E\big[(\theta_{t,a}-\mathbb E[\theta_{t,a}\mid H_t])\,
\mathbb E[\varepsilon_{t,a}\mid\theta_{t,a},H_t]\,\big|\,H_t\big]
+\mathbb E\big[\mathbb E[\varepsilon_{t,a}^2\mid\theta_{t,a},H_t]
\,\big|\,H_t\big]\\
&=\mathrm{Var}(\theta_{t,a}\mid H_t)
+\mathbb E\big[\mathrm{Var}(\varepsilon_{t,a}\mid\theta_{t,a})
\,\big|\,H_t\big]\\
&=\mathrm{Var}(\theta_{t,a}\mid H_t)+c_a(H_t),
\end{aligned}
\]
where the second equality uses $R_{t,a}=\theta_{t,a}+\varepsilon_{t,a}$
and $\mathbb E[R_{t,a}\mid H_t]=\mathbb E[\theta_{t,a}\mid H_t]$; the
fourth uses the tower property, since
$\theta_{t,a}-\mathbb E[\theta_{t,a}\mid H_t]$ is determined by
$\theta_{t,a}$ and $H_t$; the fifth uses the two identities above; and
$c_a(H_t)$ is the conditional noise variance of arm $a$. This is the second
identity.
\end{proof}

\subsection{Proof of Theorem~\ref{thm:posterior}(b)}

\begin{proof}
Since the noise is independent of the latent mean,
$\mathrm{Var}(\varepsilon_{t,a}\mid\theta_{t,a})=c_a$, so
$c_a(H_t)
=\mathbb E\big[\mathrm{Var}(\varepsilon_{t,a}\mid\theta_{t,a})\mid H_t\big]
=c_a$, and by (a) it remains to show that, conditionally on $H_t$, the
$\theta_{t,a}$ are normal and independent across arms. By Cram\'er's
decomposition theorem, applied to finite linear combinations over times
and arms, the latent means and the rewards are jointly Gaussian.
Across distinct arms, reward covariances vanish, and the noise terms
are independent of the latent means and of one another. Thus all
cross-arm covariances of the latent means and rewards vanish, giving
independence across arms. Since the actions depend only on the
observed rewards and on randomization independent of the decomposition,
conditioning on $H_t$ amounts to conditioning on the observed rewards, so
the conditional distribution of the $\theta_{t,a}$ is Gaussian and independent
across arms.
\end{proof}

\subsection{Dynamics that the rewards do not reveal}\label{app:invisible}

The following proposition states Section~\ref{sec:invisible} in general.

\begin{proposition}[Dynamics that the rewards do not
reveal]\label{prop:invisible}
Consider a Bernoulli restless bandit with independent arms and a latent
decomposition $(\theta_{t,a})$, $(\varepsilon_{t,a})$. Let $(V_{t,a})$ be a
process independent of $(\theta_{t,a})$ and $(R_{t,a})$, and for each arm
$a\in\mathcal A$ let $(\mu^a_{x,v})$ be a family of distributions on $[0,1]$ such that
$\mu^a_{x,v}$ has mean $x$ for all $x$ and $v$, and
$(x,v)\mapsto\mu^a_{x,v}(A)$ is measurable for every Borel set
$A\subseteq[0,1]$. Conditionally on $(\theta_{s,b})$, $(R_{s,b})$ and
$(V_{s,b})$, let the $\theta'_{t,a}$ be independent across $(t,a)$, with
$\theta'_{t,a}$ drawn from
\[
\frac{y^{R_{t,a}}(1-y)^{1-R_{t,a}}\,\mu^a_{\theta_{t,a},V_{t,a}}(dy)}
{\theta_{t,a}^{R_{t,a}}(1-\theta_{t,a})^{1-R_{t,a}}}.
\]
Then:
\begin{enumerate}
\item[(a)] $(\theta'_{t,a})$ and $(R_{t,a}-\theta'_{t,a})$ form a
latent decomposition of the same bandit, and its noise variance at time $t$
depends on $(V_{s,a})_s$ only through the distribution of $V_{t,a}$.
\item[(b)] Fix a policy and a time $t\in\mathbb N$. Conditionally on $H_t$, the
vector $(\theta'_{t,a})_a$ has the distribution obtained by drawing
$(X_a)_a$ from the conditional distribution of $(\theta_{t,a})_a$ given
$H_t$ and, independently, $(W_a)_a$ from the distribution of
$(V_{t,a})_a$, and then each $\theta'_{t,a}$ from $\mu^a_{X_a,W_a}$,
independently across $a$. In particular, this conditional distribution
depends on $(V_{s,a})_{s,a}$ only through the distribution of
$(V_{t,a})_a$.
\end{enumerate}
Hence Thompson sampling and UCB act identically under any two such
decompositions with the same kernels and the same distribution of
$(V_{t,a})_a$ at each time $t$.
\end{proposition}

\begin{proof}
By Definition~\ref{def:latent}, conditionally on $(\theta_{u,b})$, the
noise terms $\varepsilon_{s,a}$ are independent across $(s,a)$ with mean
zero, so, since $R_{s,a}\in\{0,1\}$, the rewards are independent with
$R_{s,a}\sim\mathrm{Bernoulli}(\theta_{s,a})$. Since $(V_{u,b})$ is
independent of $(\theta_{u,b})$ and $(R_{u,b})$, the same holds
conditionally on $(\theta_{u,b})$ and $(V_{u,b})$. Hence, conditionally on
$(\theta_{u,b})$ and $(V_{u,b})$, the pairs $(\theta'_{s,a},R_{s,a})$ are
independent across $(s,a)$, and, as in the paragraph after
Definition~\ref{def:spread}, each has the distribution in which
$\theta'_{s,a}$ is drawn from $\mu^a_{\theta_{s,a},V_{s,a}}$ and then
$R_{s,a}$ from $\mathrm{Bernoulli}(\theta'_{s,a})$.

So, conditionally on $(\theta_{u,b})$, $(V_{u,b})$ and $(\theta'_{u,b})$,
the rewards are independent with
$R_{s,a}\sim\mathrm{Bernoulli}(\theta'_{s,a})$. This conditional
distribution depends only on $(\theta'_{u,b})$, so, as in the proof of
Lemma~\ref{lem:spread}, $(\theta'_{s,a})$ and
$\varepsilon'_{s,a}=R_{s,a}-\theta'_{s,a}$ form a latent decomposition of
the same bandit, with
$\mathrm{Var}(\varepsilon'_{t,a}\mid\theta'_{t,a})
=\theta'_{t,a}(1-\theta'_{t,a})$. Its noise variance at time $t$ is
\[
\mathbb E\big[\mathrm{Var}(\varepsilon'_{t,a}\mid\theta'_{t,a})\big]
=\mathbb E\big[\theta'_{t,a}(1-\theta'_{t,a})\big]
=\mathbb E\Big[\int y(1-y)\,\mu^a_{\theta_{t,a},V_{t,a}}(dy)\Big].
\]
Since $\theta_{t,a}$ and $V_{t,a}$ are independent, this is determined by
their distributions, and so depends on $(V_{s,a})_s$ only through the
distribution of $V_{t,a}$. This proves (a).

For (b), $H_t$ is a function of $(R_{s,a})_{s<t,\,a}$ and of the
policy's randomization, which is independent of the decomposition.
Hence, conditionally on $H_t$, the vector $(\theta_{t,a})_a$ has its
conditional distribution given $H_t$, $(V_{t,a})_a$ is independent of it
and has its unconditional distribution, and each $\theta'_{t,a}$ is drawn
from $\mu^a_{\theta_{t,a},V_{t,a}}$, independently across $a$. This
proves (b).

Thompson sampling draws independently across arms from the marginal
conditional distributions of $\theta'_{t,a}$ given $H_t$, and UCB uses
their conditional means and variances, so both depend on $(V_{s,a})$
only through these marginals of the joint conditional distribution,
which by (b) is the same under two such decompositions
with the same kernels and the same distribution of $(V_{t,a})_a$ at each
$t$.
\end{proof}

Volatility clustering and long memory in Example~\ref{ex:switch} are of
this form with the same kernel: $\theta_{t,a}=s_{t,a}$, $V_{t,a}$ indicates
a volatile period, $\mu^a_{x,0}=\delta_x$, and $\mu^a_{x,1}$ is the
distribution of the latent mean in a volatile period of
Example~\ref{ex:switch}, which has mean $x$: for $x=0.2$ it puts
probability $\frac23$ on $0$ and $\frac13$ on $0.6$, for $x=0.8$ it puts
probability $\frac23$ on $1$ and $\frac13$ on $0.4$, and
$\mu^a_{x,1}=\delta_x$ for the other values of $x$, which $s_{t,a}$ never
takes. They differ only in the process
$(V_{t,a})_t$, but under both $\mathbb P(V_{t,a}=1)=\frac12$ for every
$t$: under volatility clustering because it starts uniformly and changes
in both directions with the same probability, and under long memory
because calm and volatile spells have the same length distribution and
start in the stationary regime. By Proposition~\ref{prop:invisible},
Thompson sampling and UCB therefore act identically under them, as
stated in Section~\ref{sec:invisible}.

\subsection{Proof of Corollary~\ref{cor:ts-ucb}}

\begin{proof}
We first prove (a). By Theorem~\ref{thm:posterior}(b), Thompson
sampling draws independent samples
\[
\hat\theta_a\sim\mathcal N\big(\mathbb E[R_{t,a}\mid H_t],\
\mathrm{Var}(R_{t,a}\mid H_t)-c_a\big),
\qquad a=1,2,
\]
and selects the arm with the larger sample. Suppose without loss of
generality that
$\mathbb E[R_{t,1}\mid H_t]>\mathbb E[R_{t,2}\mid H_t]$ and that the
denominator in the statement is positive. Then
\[
\hat\theta_2-\hat\theta_1\sim\mathcal N\Big(
\mathbb E[R_{t,2}\mid H_t]-\mathbb E[R_{t,1}\mid H_t],\
\mathrm{Var}(R_{t,1}\mid H_t)+\mathrm{Var}(R_{t,2}\mid H_t)-c_1-c_2\Big),
\]
which has a positive variance, so ties have probability zero and
\[
\mathbb P(\hat\theta_2>\hat\theta_1\mid H_t)
=\Phi\left(-\frac{\mathbb E[R_{t,1}\mid H_t]-\mathbb E[R_{t,2}\mid H_t]}
{\sqrt{\mathrm{Var}(R_{t,1}\mid H_t)+\mathrm{Var}(R_{t,2}\mid H_t)
-c_1-c_2}}\right).
\]
The numerator is positive and does not depend on $c_1$ or $c_2$, and
the denominator is positive and strictly decreasing in each $c_a$.
Hence the argument of $\Phi$ is strictly decreasing in each $c_a$, and
so is the probability.

We next prove (b). By Theorem~\ref{thm:posterior}(a),
\[
\mathbb E[\theta_{t,a}\mid H_t]=\mathbb E[R_{t,a}\mid H_t],
\qquad
\mathrm{Var}(\theta_{t,a}\mid H_t)=\mathrm{Var}(R_{t,a}\mid H_t)-c_a(H_t),
\]
so the UCB index is
$\mathbb E[R_{t,a}\mid H_t]+\beta\sqrt{\mathrm{Var}(R_{t,a}\mid H_t)-c_a(H_t)}$,
where
$\mathrm{Var}(R_{t,a}\mid H_t)-c_a(H_t)=\mathrm{Var}(\theta_{t,a}\mid H_t)\ge0$.
At the fixed history $H_t$, neither $\mathbb E[R_{t,a}\mid H_t]$ nor
$\mathrm{Var}(R_{t,a}\mid H_t)$ depends on the decomposition. By symmetry,
it suffices to consider arm $1$. With $\beta\ge0$, the index of arm $1$
is nonincreasing in $c_1(H_t)$ and does not depend on $c_2(H_t)$, and the
index of arm $2$ is nonincreasing in $c_2(H_t)$ and does not depend on
$c_1(H_t)$. Hence, for any fixed rule for breaking ties, the event that
UCB selects arm $1$ can only shrink as $c_1(H_t)$ increases and can only
grow as $c_2(H_t)$ increases.

Suppose finally that $c_1(H_t)=c_2(H_t)=c$ and, without loss of
generality, that
$\mathbb E[R_{t,1}\mid H_t]>\mathbb E[R_{t,2}\mid H_t]$. If
$\mathrm{Var}(R_{t,2}\mid H_t)\le\mathrm{Var}(R_{t,1}\mid H_t)$, the index
of arm $2$ is smaller than that of arm $1$ for every $c$, so UCB never
selects arm $2$. Otherwise, the index of arm $2$ minus that of arm $1$ is
\[
\beta\Big(\sqrt{\mathrm{Var}(R_{t,2}\mid H_t)-c}
-\sqrt{\mathrm{Var}(R_{t,1}\mid H_t)-c}\Big)
-\big(\mathbb E[R_{t,1}\mid H_t]-\mathbb E[R_{t,2}\mid H_t]\big).
\]
For $0\le c<\mathrm{Var}(R_{t,1}\mid H_t)$, its derivative with respect
to $c$ is
\[
\beta\left(\frac{1}{2\sqrt{\mathrm{Var}(R_{t,1}\mid H_t)-c}}
-\frac{1}{2\sqrt{\mathrm{Var}(R_{t,2}\mid H_t)-c}}\right),
\]
which is nonnegative since
$\mathrm{Var}(R_{t,2}\mid H_t)>\mathrm{Var}(R_{t,1}\mid H_t)$ and
$\beta\ge0$, and the difference is continuous at
$c=\mathrm{Var}(R_{t,1}\mid H_t)$. Hence the index of arm $2$ minus that
of arm $1$ is nondecreasing in $c$. Therefore, for any fixed rule for
breaking ties, the event that UCB selects arm $2$ can only grow as $c$
increases.
\end{proof}

\subsection{Conditional noise variances in Example~\ref{ex:switch}
(Section~\ref{sec:bern-explore})}
\label{app:cond-noise}

We prove the claim in Section~\ref{sec:bern-explore} that, after every
history, the conditional noise variances of the five decompositions in
Example~\ref{ex:switch} are $0.16$, $0.19$, $0.12$, $0.12$ and $0$.

\begin{proof}
By Section~\ref{sec:bern-explore}, the conditional noise variance is
$c(H_t)=\mathbb E[\theta_t(1-\theta_t)\mid H_t]$.

\emph{Regime switching.} Since $\theta_t(1-\theta_t)=0.16$ in both
states, $c(H_t)=0.16$.

\emph{Smooth switching.} We have
\[
\theta_t(1-\theta_t)
=\tfrac14-\tfrac{2}{100}(e_t+e_{t+1})^2
=0.25-0.08\,\mathbf 1\{e_t=e_{t+1}\}.
\]
The signs form a Markov
chain in which $e_{t+1}=e_t$ with probability $\frac34$ given
$(e_1,\dots,e_t)$. Hence
$\mathbb P(e_{t+1}=e_t\mid H_t)=\frac34$, and
\[
c(H_t)=0.25-0.08\times\tfrac34=0.19 .
\]

\emph{Volatility clustering and long memory.} Let $V_t$ indicate a volatile
period. Both decompositions are of the form in
Proposition~\ref{prop:invisible} with the kernel $(\mu_{x,v})$ given after
it, so, by Proposition~\ref{prop:invisible}(b), conditionally on $H_t$, the
latent mean $\theta_t$ is drawn from $\mu_{X,W}$, where $X$ has the
conditional distribution of $s_t$ given $H_t$, and $W$ is independent of
$X$ and has the distribution of $V_t$. Hence
\[
c(H_t)=\mathbb E\big[g(X,W)\big],
\qquad
g(x,v)=\int y(1-y)\,\mu_{x,v}(dy).
\]
In calm periods, $g(x,v)=x(1-x)=0.16$ for both states. In volatile
periods, $g(x,v)=\frac13\times0.6\times0.4=0.08$ for both states. So $g$
depends only on $v$, and since $\mathbb P(W=1)=\frac12$,
\[
c(H_t)=\tfrac12\times0.16+\tfrac12\times0.08=0.12
\]
under both decompositions.

\emph{No noise.} Since $\theta_t\in\{0,1\}$, $c(H_t)=0$.
\end{proof}

\subsection{Spreads}\label{app:spread}

\begin{definition}[Spread]\label{def:spread}
Let $(\theta_t)$, $(\varepsilon_t)$ be a latent decomposition of a
Bernoulli arm. A \emph{spread} of it is a process $(\theta'_t)$ with
values in $[0,1]$, defined on the probability space of the rewards,
enlarged if necessary, such that, conditionally on $(\theta_s)$, the
pairs $(\theta'_t,R_t)$ are independent across $t$, with a distribution
that depends on $(\theta_s)$ only through $\theta_t$, and
\[
\mathbb E[\theta'_t\mid\theta_t]=\theta_t,\qquad
\mathbb P\big(R_t=1\mid(\theta_s),\theta'_t\big)=\theta'_t.
\]
Its \emph{perturbation} is $\zeta_t=\theta'_t-\theta_t$, and its noise is
$\varepsilon'_t=R_t-\theta'_t$.
\end{definition}

In particular, for each $t$, the distribution of $\theta'_t$ is a
mean-preserving spread of that of $\theta_t$ \citep{rothschild1970}.
Given $\theta_t$, the distribution of $\theta'_t$ determines that of
$(\theta'_t,R_t)$. Let $(\mu_x)_{x\in[0,1]}$ be a family of distributions
on $[0,1]$ such that $\mu_x$ has mean $x$ for every $x$ and
$x\mapsto\mu_x(A)$ is measurable for every Borel set $A\subseteq[0,1]$.
There is a spread in which $\theta'_t$ has distribution $\mu_{\theta_t}$
given $\theta_t$: conditionally on $(\theta_s)$ and $(R_s)$, draw the
$\theta'_t$ independently across $t$ from
\[
\frac{y^{R_t}(1-y)^{1-R_t}\,\mu_{\theta_t}(dy)}
{\theta_t^{R_t}(1-\theta_t)^{1-R_t}}.
\]
Consider the experiment in which $\theta'_t$ is drawn from
$\mu_{\theta_t}$ and then $R_t$ from $\mathrm{Bernoulli}(\theta'_t)$.
Since $\mu_x$ has mean $x$, in this experiment $R_t$ is
$\mathrm{Bernoulli}(\theta_t)$, as it is given $\theta_t$ under the
decomposition $(\theta_t)$, $(\varepsilon_t)$, and the denominator is the
probability that $R_t$ takes its value. The display is therefore the
posterior of $\theta'_t$ given $R_t$ in this experiment, so
$(\theta'_t,R_t)$ has the joint distribution of the experiment. We call
$(\mu_x)$ the \emph{kernel} of the spread.

\begin{lemma}\label{lem:spread}
Every spread $(\theta'_t)$ of a latent decomposition $(\theta_t)$,
$(\varepsilon_t)$ of a Bernoulli arm, with noise
$\varepsilon'_t=R_t-\theta'_t$, is a latent decomposition of the same
bandit, and its noise variance is lower by the variance of the perturbation:
for every $t\in\mathbb N$,
\[
\mathbb E\big[\mathrm{Var}(\varepsilon'_t\mid\theta'_t)\big]
=\mathbb E\big[\mathrm{Var}(\varepsilon_t\mid\theta_t)\big]
-\mathbb E\big[\mathrm{Var}(\zeta_t\mid\theta_t)\big].
\]
\end{lemma}

\begin{proof}
Conditionally on $(\theta_s)$, the pairs $(\theta'_t,R_t)$ are
independent across $t$, so, conditionally on $(\theta_s)$ and
$(\theta'_s)$, the rewards are independent, and by
Definition~\ref{def:spread},
\[
\mathbb P\big(R_t=1\mid(\theta_s),(\theta'_s)\big)
=\mathbb P\big(R_t=1\mid(\theta_s),\theta'_t\big)
=\theta'_t .
\]
This conditional distribution depends only on $(\theta'_s)$, so,
conditionally on $(\theta'_s)$ alone, the rewards are independent with
$R_t\sim\mathrm{Bernoulli}(\theta'_t)$. Hence, conditionally on
$\theta'_t$, the noise $\varepsilon'_t=R_t-\theta'_t$ has mean zero and
is independent of $(\theta'_s,\varepsilon'_s)_{s\ne t}$, with a
distribution that depends only on $\theta'_t$, in the same way for every
$t$. Since $\theta'_t+\varepsilon'_t=R_t$, $(\theta'_t)$,
$(\varepsilon'_t)$ is a latent decomposition of the same bandit.

Since $R_t\in\{0,1\}$ has conditional mean $\theta_t$ given $\theta_t$,
by Definition~\ref{def:latent}, and $\theta'_t$ given $\theta'_t$,
\[
\mathrm{Var}(\varepsilon_t\mid\theta_t)=\theta_t(1-\theta_t),
\qquad
\mathrm{Var}(\varepsilon'_t\mid\theta'_t)=\theta'_t(1-\theta'_t).
\]
Since $\mathbb E[\theta'_t\mid\theta_t]=\theta_t$ and
$\mathrm{Var}(\theta'_t\mid\theta_t)=\mathrm{Var}(\zeta_t\mid\theta_t)$,
\[
\begin{aligned}
\mathbb E[\theta'_t(1-\theta'_t)\mid\theta_t]
&=\theta_t-\mathbb E[\theta_t'^{\,2}\mid\theta_t]\\
&=\theta_t-\theta_t^2-\mathrm{Var}(\zeta_t\mid\theta_t)\\
&=\theta_t(1-\theta_t)-\mathrm{Var}(\zeta_t\mid\theta_t).
\end{aligned}
\]
Taking expectations gives the identity.
\end{proof}

\subsection{Mixing and the shift (Section~\ref{sec:bern-ts-explore})}
\label{app:two-seq}

Mixing with $\lambda\in[0,1]$ is the spread of the regime-switching
decomposition $\theta_t=s_t$ with kernel
\[
\mu_x=(1-\lambda)\,\delta_x+\lambda\,\mathrm{Bernoulli}(x),
\]
where $\delta_x$ is the point mass at $x$. The shift by
$\kappa\in[0,l]$ is the spread of the regime-switching decomposition with
kernel
\[
\mu_x=\tfrac12\,\delta_{x-\kappa}+\tfrac12\,\delta_{x+\kappa}
\]
for $x\in\{l,1-l\}$, which lies on $[0,1]$ since $\kappa\le l$, and
$\mu_x=\delta_x$ for the other values of $x$, which $\theta_t=s_t$ never
takes.

We prove the claims in Section~\ref{sec:bern-ts-explore} about
them: their noise variances are $(1-\lambda)\,l(1-l)$ and
$l(1-l)-\kappa^2$, so that mixing with $\lambda=1$ has no noise; for
$\lambda>0$, mixing can reverse the order of the two states; and the
shift with $\kappa_1+\kappa_2<1-2l$ preserves the order.

\begin{proof}
The regime-switching decomposition $\theta_t=s_t$ has noise variance
$\mathbb E[s_t(1-s_t)]=l(1-l)$, since $s(1-s)=l(1-l)$ for both $s=l$ and
$s=1-l$.

Given $s_t$, $\theta'_t$ has distribution $\mu_{s_t}$. Under mixing,
this has variance $\lambda\,s_t(1-s_t)$, so
$\mathrm{Var}(\zeta_t\mid s_t)=\lambda\,l(1-l)$, and by
Lemma~\ref{lem:spread} the noise variance is
\[
l(1-l)-\lambda\,l(1-l)
=(1-\lambda)\,l(1-l).
\]
Under the shift, $\mu_{s_t}$ has variance $\kappa^2$, so
$\mathrm{Var}(\zeta_t\mid s_t)=\kappa^2$, and by Lemma~\ref{lem:spread}
the noise variance is $l(1-l)-\kappa^2$.

Moreover, for $\lambda>0$, an arm in state $l$ has $\theta'_t=1$ with
probability $\lambda l$ under mixing, and an arm in state $1-l$ has
$\theta'_t=0$ with probability $\lambda l$. For two arms in different
states, with independent randomness, both happen with probability
$\lambda^2l^2>0$, and then the order of their latent means is reversed.

Finally, let two arms be shifted by $\kappa_1$ and $\kappa_2$ with
$\kappa_1+\kappa_2<1-2l$. Given the states, $\theta'_{t,a}$ has
distribution $\mu_{s_{t,a}}$, which is supported on
$[s_{t,a}-\kappa_a,s_{t,a}+\kappa_a]$. So an arm $a$ in state $1-l$ and
an arm $b$ in state $l$ satisfy, almost surely,
\[
\begin{aligned}
\theta'_{t,a}-\theta'_{t,b}
&\ge(1-l-\kappa_a)-(l+\kappa_b)\\
&=1-2l-\kappa_a-\kappa_b\\
&>0 .
\end{aligned}
\]
\end{proof}

\subsection{Proof of Theorem~\ref{prop:bern-ts}}

\begin{proof}
Mixing with $\lambda$ and the shift by $\kappa_a$ are the spreads of the
regime-switching decomposition $\theta_{t,a}=s_{t,a}$ with kernel
$\mu^a_x$ for each $a$, where the kernel is given by $\mu_x$ of
Appendix~\ref{app:two-seq}, with $\kappa_a$ in place of $\kappa$ for the
shift.

Recall that, conditionally on $H_t$, the states $s_{t,1}$ and $s_{t,2}$
are independent with $\mathbb P(s_{t,a}=1-l\mid H_t)=q_{t,a}$. Thompson
sampling therefore draws independent samples $\hat\theta_a$ from
$\mu^a_{X_a}$ conditionally on $H_t$, $a=1,2$, where, conditionally on
$H_t$, the $X_a$ are independent, $X_a=1-l$ with probability $q_{t,a}$
and $X_a=l$ otherwise; it selects the arm with the larger sample and
breaks ties uniformly at random. By Theorem~\ref{thm:posterior}(a),
\[
\mathbb E[R_{t,a}\mid H_t]=\mathbb E[X_a\mid H_t]=l+(1-2l)\,q_{t,a},
\]
so $\mathbb E[R_{t,1}\mid H_t]>\mathbb E[R_{t,2}\mid H_t]$ if and only if
$q_{t,1}>q_{t,2}$, since $1-2l>0$. By symmetry between the two arms, we
assume $q_{t,1}\ge q_{t,2}$, so that arm $2$ has the smaller
$\mathbb E[R_{t,a}\mid H_t]$ and $|q_{t,1}-q_{t,2}|=q_{t,1}-q_{t,2}$.

We first prove (a). Mixing yields noise variance $c$ when
$\lambda=1-c/\big(l(1-l)\big)$. Each sample is $\hat\theta_a=X_a$ if arm
$a$ is not mixed, which has probability $1-\lambda$, and
$\hat\theta_a=Y_a\in\{0,1\}$ otherwise, where $Y_a=1$ with probability
$\mathbb E[X_a]=l+(1-2l)\,q_{t,a}$; the two arms are mixed
independently.

If neither arm is mixed, arm $2$ has the larger sample when $X_2=1-l$ and
$X_1=l$, and the samples tie when $X_1=X_2$, so Thompson sampling
selects arm $2$ with probability
\[
q_{t,2}(1-q_{t,1})
+\tfrac12\big(q_{t,1}q_{t,2}+(1-q_{t,1})(1-q_{t,2})\big)
=\tfrac12\big(1-(q_{t,1}-q_{t,2})\big).
\]
If only arm $1$ is mixed, then $Y_1\in\{0,1\}$ and $X_2\in(0,1)$, so
arm $2$ is selected if and only if $Y_1=0$, which has probability
$1-l-(1-2l)\,q_{t,1}$. If only arm $2$ is mixed, arm $2$ is selected if
and only if $Y_2=1$, which has probability $l+(1-2l)\,q_{t,2}$. These two
probabilities sum to $1-(1-2l)(q_{t,1}-q_{t,2})$.

If both arms are mixed, the computation in the first case with $Y_a=1$ in
place of $X_a=1-l$, and the corresponding probabilities
$l+(1-2l)\,q_{t,a}$ in place of $q_{t,a}$, gives the probability
\[
\tfrac12\big(1-(1-2l)(q_{t,1}-q_{t,2})\big).
\]
Hence Thompson sampling selects arm $2$ with probability
\[
\begin{aligned}
&(1-\lambda)^2\,\tfrac12\big(1-(q_{t,1}-q_{t,2})\big)
+\lambda(1-\lambda)\big(1-(1-2l)(q_{t,1}-q_{t,2})\big)
+\lambda^2\,\tfrac12\big(1-(1-2l)(q_{t,1}-q_{t,2})\big)\\
&=(1-\lambda)^2\,\tfrac12\big(1-(q_{t,1}-q_{t,2})\big)
+\big(1-(1-\lambda)^2\big)\,
\tfrac12\big(1-(1-2l)(q_{t,1}-q_{t,2})\big)\\
&=\tfrac12\big(1-(1-2l)(q_{t,1}-q_{t,2})\big)
-(1-\lambda)^2\,l\,(q_{t,1}-q_{t,2})\\
&=\tfrac12\big(1-(q_{t,1}-q_{t,2})\big)
+\big(1-(1-\lambda)^2\big)\,l\,(q_{t,1}-q_{t,2}).
\end{aligned}
\]
Substituting
$1-\lambda=c/\big(l(1-l)\big)$ gives
\[
\tfrac12\big(1-(q_{t,1}-q_{t,2})\big)
+\Big(1-\frac{c^2}{l^2(1-l)^2}\Big)\,l\,(q_{t,1}-q_{t,2}).
\]
Since $l>0$, this
is strictly decreasing in $c$ on $[0,l(1-l)]$ whenever
$q_{t,1}>q_{t,2}$.

We next prove (b). Each sample is $\hat\theta_a=X_a+\kappa_a\sigma_a$,
where $\sigma_a$ equals $1$ and $-1$ with equal probability,
independently. If $X_1=X_2$, then
\[
\mathbb P(\hat\theta_1>\hat\theta_2\mid X_1,X_2)
=\mathbb P(\hat\theta_2>\hat\theta_1\mid X_1,X_2).
\]
If $X_2=1-l$ and $X_1=l$, then
\[
\hat\theta_2-\hat\theta_1\ge1-2l-\kappa_1-\kappa_2>0,
\]
so arm $2$ is selected, and likewise arm $1$ is selected if $X_1=1-l$
and $X_2=l$. Hence Thompson sampling selects arm $2$ with a probability
that does not depend on $\kappa_1$ and $\kappa_2$.
\end{proof}

\subsection{Proof of the claims in Table~\ref{tab:same-noise}}\label{app:table2}

\begin{proof}
D1 and D2 (Example~\ref{ex:d1d2}), mixing with $\lambda$ and the shift
by $\kappa$ are spreads of the regime-switching decomposition
$\theta_{t,a}=s_{t,a}$. D1 has the kernel
\[
\mu_x=\tfrac12\,\delta_{x-0.1}+\tfrac12\,\delta_{x+0.1}
\]
for $x=0.2$, and $\mu_x=\delta_x$ for the other values of $x$; D2 is the
same with $0.8$ in place of $0.2$. Mixing with $\lambda$ has the kernel
\[
\mu_x=(1-\lambda)\,\delta_x+\lambda\,\mathrm{Bernoulli}(x),
\]
and the shift by $\kappa$ has the kernel
\[
\mu_x=\tfrac12\,\delta_{x-\kappa}+\tfrac12\,\delta_{x+\kappa}
\]
for $x\in\{0.2,0.8\}$, and $\mu_x=\delta_x$ for the other values of $x$.
Table~\ref{tab:same-noise} uses $\lambda=\frac1{32}$ and
$\kappa=\sqrt{0.005}$. The state starts uniformly and is redrawn
uniformly, so $\mathbb P(s_{t,a}=0.2)=\frac12$ for every $t$.

We use the history $H_2$ in which arm $1$ was selected at time $1$ and
gave reward $1$. Since $\mathbb P(s_1=0.8\mid R_1=1)=0.8$ and the state
is kept with probability $\frac12$,
\[
q_{2,1}=\tfrac12\times0.8+\tfrac12\times\tfrac12=0.65,
\qquad
q_{2,2}=\tfrac12 .
\]
Hence
$\mathbb E[R_{2,1}\mid H_2]=0.59$,
$\mathrm{Var}(R_{2,1}\mid H_2)=0.59\times0.41=0.2419$,
$\mathbb E[R_{2,2}\mid H_2]=0.5$ and
$\mathrm{Var}(R_{2,2}\mid H_2)=0.25$.

\emph{Upper left cell.} Volatility clustering and long memory both have
noise variance $0.12$ at every $t$ (Example~\ref{ex:switch}), and
Appendix~\ref{app:invisible} shows that UCB and Thompson sampling act
identically under both.

\emph{Upper right cell.} The conditional noise variance of arm $a$ is
$c_a(H_t)=\mathbb E[\theta'_{t,a}(1-\theta'_{t,a})\mid H_t]$.
Conditionally on $s_{t,a}$ and $H_t$, $\theta'_{t,a}$ has distribution
$\mu_{s_{t,a}}$, which has mean $s_{t,a}$, so
\[
\begin{aligned}
&\mathbb E[\theta'_{t,a}(1-\theta'_{t,a})\mid s_{t,a},H_t]\\
&=s_{t,a}-\mathbb E[\theta_{t,a}'^{\,2}\mid s_{t,a},H_t]\\
&=s_{t,a}(1-s_{t,a})-\mathrm{Var}(\theta'_{t,a}\mid s_{t,a},H_t).
\end{aligned}
\]
Here $s_{t,a}(1-s_{t,a})=0.16$ in both states, and
$\mathrm{Var}(\theta'_{t,a}\mid s_{t,a},H_t)$ equals $0.16\,\lambda$ under
mixing with $\lambda$ and $\kappa^2$ under the shift by $\kappa$, in both
states. So under each of them, both arms have the same conditional noise
variance after every history, namely $(1-\lambda)\times0.16$ under mixing
and $0.16-\kappa^2$ under the shift. These equal $0.155$ for mixing with
$\frac1{32}$ and the shift by $\sqrt{0.005}$, which therefore have noise
variance $0.155$. The UCB index of arm $a$ is then
\[
\mathbb E[R_{t,a}\mid H_t]+\beta\sqrt{\mathrm{Var}(R_{t,a}\mid H_t)-0.155}
\]
under both, so UCB acts identically. Since $q_{2,1}>q_{2,2}$, by
Theorem~\ref{prop:bern-ts}(a), Thompson sampling selects arm $2$ after
$H_2$ with a strictly larger probability under mixing with $\frac1{32}$
than under regime switching, which is mixing with $\lambda=0$. By
Theorem~\ref{prop:bern-ts}(b), since $2\sqrt{0.005}<0.6$, it selects arm
$2$ with the same probability under the shift by $\sqrt{0.005}$ as under
regime switching, which is the shift by $0$. So Thompson sampling acts
differently under mixing and the shift.

\emph{Lower left cell.} D1 and D2 have noise variance $0.155$
(Example~\ref{ex:d1d2}). For UCB, the conditional noise variance of arm
$a$ is $0.16-0.01\,(1-q_{t,a})$ under D1 and $0.16-0.01\,q_{t,a}$ under
D2 (Example~\ref{ex:d1d2}). After $H_2$, it is $0.155$ for arm $2$ under
both, and $0.1565$ and $0.1535$ for arm $1$ under D1 and D2. By
Theorem~\ref{thm:posterior}(a), UCB then selects arm $2$ if and only
if, up to ties,
\[
\beta>\frac{0.09}{\sqrt{0.095}-\sqrt{0.2419-c_1(H_2)}},
\]
where $0.2419-c_1(H_2)$ is $0.0854$ under D1 and $0.0884$ under D2, so
the threshold is strictly smaller under D1. For every $\beta$ strictly
between the two thresholds, for example $\beta=6$, UCB selects arm $2$
under D1 and arm $1$ under D2.

Under D1, by
Proposition~\ref{prop:invisible}(b), Thompson sampling draws independent
samples $\hat\theta_a$ equal to $0.8$ if $X_a=0.8$ and to $0.2\pm0.1$
with an independent sign if $X_a=0.2$, where the $X_a$ are independent
and $X_a=0.8$ with probability $q_{t,a}$. If the $X_a$ differ, the arm
with $X_a=0.8$ has the larger sample, since $0.3<0.8$. If both equal
$0.2$, the difference of the samples has the same distribution as its
negative, and if both equal $0.8$, the samples tie. So Thompson sampling selects each arm with
the same probability as under regime switching, after every history. The
same argument applies to D2, with $0.2<0.7$, so Thompson sampling acts
identically under D1 and D2.

Shifts by different $\kappa$ have different noise variances $0.16-\kappa^2$
(Appendix~\ref{app:two-seq}), and Thompson sampling acts identically
under them (Theorem~\ref{prop:bern-ts}(b)). For UCB, by the upper right
cell, both arms have conditional noise variance $c=0.16-\kappa^2$ after
$H_2$, so, by Theorem~\ref{thm:posterior}(a), UCB selects arm $2$ after
$H_2$ if and only if, up to ties,
\[
\beta>\frac{0.09}{\sqrt{0.25-c}-\sqrt{0.2419-c}},
\]
and this threshold is strictly decreasing in $c$. Hence UCB acts
differently under shifts by different $\kappa$.

\emph{Lower right cell.} D1 and mixing with $\frac1{32}$ both have noise
variance $0.155$ (Example~\ref{ex:d1d2} and the upper right cell). By the
lower left cell, Thompson sampling acts under D1 as under regime
switching, so, by the upper right cell, after $H_2$ it selects arm $2$
with a different probability under D1 than under mixing. For UCB, the
conditional noise variance of arm $a$ is $0.16-0.01\,(1-q_{t,a})$ under D1
(Example~\ref{ex:d1d2}) and $0.155$ under mixing. After $H_2$, it is
$0.155$ for arm $2$ under both, and $0.1565$ and $0.155$ for arm $1$
under D1 and mixing. By Theorem~\ref{thm:posterior}(a), UCB then selects
arm $2$ if and only if, up to ties,
\[
\beta>\frac{0.09}{\sqrt{0.095}-\sqrt{0.2419-c_1(H_2)}},
\]
where $0.2419-c_1(H_2)$ is $0.0854$ under D1 and $0.0869$ under mixing,
so the threshold is strictly smaller under D1. For every $\beta$ strictly
between the two thresholds, UCB selects arm $2$ under D1 and arm $1$
under mixing.

Mixing with different $\lambda$ has different noise variances
$(1-\lambda)\times0.16$ (Appendix~\ref{app:two-seq}). Since
$q_{2,1}>q_{2,2}$, Thompson sampling selects arm $2$ after $H_2$ with
different probabilities under them (Theorem~\ref{prop:bern-ts}(a)), and,
by the argument for the shift in the lower left cell with
$c=(1-\lambda)\times0.16$, so does UCB for some $\beta$.
\end{proof}

\subsection{Proof of Corollary~\ref{thm:observer}}\label{app:observer}
\begin{proof}
Fix a history $H_t$.
By Theorem~\ref{thm:posterior}(b), the posterior of the latent mean
of arm~$a$ under the first decomposition is Gaussian with mean $m_{t,a}$
and variance $\operatorname{Var}(R_{t,a}\mid H_t)-c_a$. Adding independent Gaussian decision
noise gives a score with distribution
\[
  \mathcal N\!\left(m_{t,a},\,\operatorname{Var}(R_{t,a}\mid H_t)-c_a+\nu_a^2\right).
\]
The second rule gives the same distribution since
$c_a-\nu_a^2=c'_a-(\nu'_a)^2$. The scores are conditionally
independent across arms under each rule. Thus the score vectors
have the same conditional law, as do the actions, with ties broken
uniformly.
Given the history $H_t$, the current action is determined using fresh
private randomization independent of the reward process. Thus, for any
arm $a$ and measurable set $B$,
\[
\mathbb P(A_t=a,\,R_{t,A_t}\in B\mid H_t)
=\mathbb P(A_t=a\mid H_t)\,\mathbb P(R_{t,a}\in B\mid H_t).
\]
The first factor is common to both rules, and the second is common to
both decompositions. Induction on $t$ therefore gives the same joint law
of actions and observed rewards at every horizon.
\end{proof}

\subsection{Proof of Theorem~\ref{thm:directed}}\label{app:observer-kind}
\begin{proof}
The rewards of arm~2 are i.i.d.\ Bernoulli with mean $0.5$.
Independently, arm~1 has a hidden Markov state $s_t\in\{0.3,0.6\}$.
Arm~1's next state is high with probability $1/2$ if its current state
is low and $3/4$ if it is high, whether or not arm~1 is pulled. The
state starts in its stationary distribution, in which it is high with
probability $2/3$. Given the state path, the rewards of
arm~1 are independent with $R_{t,1}\sim\mathrm{Bernoulli}(s_t)$.

\emph{The two decompositions.}
In both, $\theta_{t,2}=0.5$. In the low state, $\theta_{t,1}=0.3$.
In the high state, draw $\theta_{t,1}$ afresh from the corresponding
row of the table.
\begin{center}
\begingroup
\setlength{\tabcolsep}{6pt}
\renewcommand{\arraystretch}{1.19}
\begin{tabular}{@{}lcc@{}}
\toprule
Decomposition & Probability $3/4$ & Probability $1/4$ \\
\midrule
1 & $0.55$ & $0.75$ \\
2 & $0.65$ & $0.45$ \\
\bottomrule
\end{tabular}
\endgroup
\end{center}
The second row is the mirror image of the first about $0.6$. Both have mean
$0.6$ and variance $0.0075$. Under each decomposition, let the rewards
be conditionally independent Bernoulli draws given the latent means,
with success probabilities $\theta_{t,a}$. Since
$\mathbb E[\theta_{t,1}\mid s_t]=s_t$ under both decompositions,
averaging over the fresh draws recovers independent Bernoulli rewards
with parameters $s_t$ given the state path. Thus, both decompositions
generate the same reward process.

\emph{Posterior mean and variance.}
Let $q_t=\mathbb P(s_t=0.6\mid H_t)$, which is the same under both
decompositions because their state dynamics and reward likelihoods agree.
Since $q_1=2/3$ and the transition probabilities to the
high state are $1/2$ and $3/4$, we have $1/2\leq q_t\leq 3/4$ after every
history. Under both decompositions, the latent mean of arm~1 has the same
posterior mean and variance:
\[
m_{t,1}=0.3+0.3q_t,\qquad
\sigma_{t,1}^2=0.0075q_t+0.09q_t(1-q_t).
\]
The latter is a quadratic in $q_t$, yielding
$0.15\leq\sigma_{t,1}\leq0.1625$. Thus, for any $\beta\in[0.4,1.2]$, the
bonus $\beta\sigma_{t,1}$ lies strictly between $0.05$ and $0.2$.

\emph{Choices.}
To sample from the posterior for arm~1, first draw a state
from its posterior and then draw the latent mean conditional on that
state. Arm~2 always scores $0.5$. Under rule~(a), the low-state draw
loses and both high-state draws win. Under rule~(b), the bonus leaves
$0.3$ below $0.5$ and lifts $0.45$ above it. Thus both rules choose
arm~1 exactly when the sampled state is high. Each selects it with
probability $q_t$ after every history. Induction on $t$
gives observational equivalence.

Without the bonus in rule~(b), only a draw of $0.65$ wins. The bonus
therefore raises the choice probability from $3q_t/4$ to $q_t$ after
every history. Initially $m_{1,1}=0.5$ and $q_1=2/3$, so this
probability rises from $1/2$ to $2/3$.
After a failure on the first pull of arm~1, the state in that period is
high with posterior probability $8/15$, so the next period has
$q_t=\frac12+\frac14\cdot\frac8{15}=\frac{19}{30}$ and $m_{t,1}=0.49$.
\end{proof}

\noindent\emph{How small can the example be?}
Suppose arm~2 has a known latent mean, there are no ties, and both
rules choose arm~1 with probability $p\in(0,1)$ at a given history.
If both posteriors for arm~1 had at most two support points, each rule
would select arm~1 exactly when the upper point of its posterior is
drawn. Thus, both posteriors must assign probability $p$ to their upper
point. Their common mean $m$ and standard deviation $\sigma$ would then
determine the same two points,
\[
   m-\sigma\sqrt{p/(1-p)},\qquad m+\sigma\sqrt{(1-p)/p}.
\]
The two posteriors would therefore be identical, so Thompson sampling
alone would select arm~1 with probability $p$ under both decompositions, and
the bonus would have no effect.
Thus, for the bonus to change the choice probability,
at least one posterior needs three or more support points.
The construction attains this bound.

\subsection{Proof of the claims in Table~\ref{tab:three-bernoulli-decompositions}}
\label{app:table1}

Arm~1 is the two-state Bernoulli arm of Example~\ref{ex:switch}.
Independently, the rewards of arm~2 are i.i.d.\ Bernoulli with known mean
$0.7$. Write $\theta_t=\theta_{t,1}$ and
$q_t=\mathbb P(s_t=0.8\mid H_t)$. Volatility clustering and long
memory are defined in Example~\ref{ex:switch}.

\emph{Spread E.}
Given the state path, draw the latent means independently from the
distribution in the table for the current state.
\begin{center}
\begingroup
\setlength{\tabcolsep}{6pt}
\renewcommand{\arraystretch}{1.19}
\begin{tabular}{@{}lccccccc@{}}
\toprule
& \multicolumn{2}{c}{$s_t=0.2$} && \multicolumn{4}{c@{}}{$s_t=0.8$}\\
\cmidrule(lr){2-3}\cmidrule(l){5-8}
$\theta_t$ & $0$ & $0.4$ && $0.4$ & $0.6$ & $0.9$ & $1$\\
Probability & $1/2$ & $1/2$ && $1/6$ & $1/12$ & $2/3$ & $1/12$\\
\bottomrule
\end{tabular}
\endgroup
\end{center}
In each state, the latent mean has mean $s_t$ and variance $0.04$. Given
the latent means, draw independent Bernoulli rewards with success probabilities $\theta_t$.
Averaging over the fresh draws recovers independent Bernoulli rewards
with parameters $s_t$ given the state path. Thus all three decompositions
generate the same reward process and yield the same $q_t$.

\emph{Posterior mean and variance.}
Recall from Example~\ref{ex:switch} that under volatility clustering and
long memory, $\theta_t=s_t$ in calm periods, whereas in volatile periods
$\theta_t$ is $0$ or $0.6$ when $s_t=0.2$, and $1$ or $0.4$ when
$s_t=0.8$, with probabilities $2/3$ and $1/3$ in each case. Given $s_t$
and $H_t$, calm and volatile periods remain equally likely
(Appendix~\ref{app:invisible}), so $\theta_t$ has the following
distribution in each state.
\begin{center}
\begingroup
\setlength{\tabcolsep}{6pt}
\renewcommand{\arraystretch}{1.19}
\begin{tabular}{@{}lccccccc@{}}
\toprule
& \multicolumn{3}{c}{$s_t=0.2$} && \multicolumn{3}{c@{}}{$s_t=0.8$}\\
\cmidrule(lr){2-4}\cmidrule(l){6-8}
$\theta_t$ & $0$ & $0.2$ & $0.6$ && $0.4$ & $0.8$ & $1$\\
Probability & $1/3$ & $1/2$ & $1/6$ && $1/6$ & $1/2$ & $1/3$\\
\bottomrule
\end{tabular}
\endgroup
\end{center}
As under Spread~E, the latent mean has mean $s_t$ and variance $0.04$ in
each state. Since $s_t(1-s_t)=0.16$ in both states, all three
decompositions have noise variance $c=0.16-0.04=0.12$. They also
give the same posterior mean and variance of $\theta_t$:
\[
 m_{t,1}=0.2+0.6q_t,\qquad
 \sigma_{t,1}^2=0.04+0.36q_t(1-q_t).
\]

\emph{Choice probabilities and observational equivalence.}
Since the state is redrawn uniformly at random with probability $0.5$
each period, the next state is high with probability $3/4$ if the
current state is high and $1/4$ if it is low. Hence
$1/4\leq q_t\leq3/4$, so the bonus $\sigma_{t,1}/2$ lies strictly between
$0.1$ and $0.2$. Since arm~2 always scores $0.7$, adding the bonus
changes the choice only when the draw of $\theta_t$ is $0.6$. Summing the
probabilities of the draws in the two tables that win against arm~2 gives
the following probabilities of selecting arm~1:
\[
\begin{array}{lcc}
\toprule
\text{Decomposition} & \text{TS} & \text{TS + bonus}\\
\midrule
\text{Volatility clustering or long memory} & 5q_t/6 & (1+4q_t)/6\\
\text{Spread E} & 3q_t/4 & 5q_t/6\\
\bottomrule
\end{array}
\]
After every history, Thompson sampling alone under volatility clustering
or long memory and Thompson sampling with the bonus under Spread~E both
select arm~1 with probability $5q_t/6$. The conditional distribution of
the next reward given the history and selected arm is also the same.
Induction on $t$ gives observational equivalence. A success on arm~1
at $t=1$ gives $\mathbb P(s_1=0.8\mid H_2)=0.8$, so
$q_2=1/4+0.8/2=0.65$, yielding the posterior mean and variance and
the choice probabilities in Table~\ref{tab:three-bernoulli-decompositions}.

\emph{Variation in the latent mean.}
The pair of states
$(s_t,s_{t+1})$ is (low, low), (low, high), (high, low) or (high, high)
with probabilities $3/8$, $1/8$, $1/8$ and $3/8$. Under Spread~E,
$\theta_t$ and $\theta_{t+1}$ are drawn independently from the table for
Spread~E given the two states, and averaging over the pairs of states
gives
\[
 \mathbb E\bigl[|\theta_{t+1}-\theta_t|\bigr]=\frac{47}{160}\approx0.294,\qquad
 \mathbb P(\theta_{t+1}\ne\theta_t)=\frac{39}{64}\approx0.609.
\]
Under volatility clustering and long memory, let $h$ be the stationary
probability that a spell ends at time $t$. Periods $t$ and $t+1$ are then
both calm or both volatile with probability $(1-h)/2$ each, and calm then
volatile or volatile then calm with probability $h/2$ each. Averaging
also over these four cases gives
\[
 \mathbb E\bigl[|\theta_{t+1}-\theta_t|\bigr]=\frac{23}{90}+\frac{17h}{180},\qquad
 \mathbb P(\theta_{t+1}\ne\theta_t)=\frac5{12}+\frac{7h}{12}.
\]
Here $h=0.1$ under volatility clustering, which gives $0.265$ and
$0.475$, and
$h=1/\mathbb E[D]=\bigl(\sum_{k\geq1}k^{-3/2}\bigr)^{-1}\approx0.383$
under long memory, which gives $0.292$ and $0.640$.
\qed

\end{document}